\documentclass[10pt,journal,compsoc]{IEEEtran}

\ifdefined\pdfminorversion
\fi
\usepackage[margin=1in]{geometry}
\usepackage{amsmath,amssymb,amsthm}
\usepackage{graphicx,adjustbox}
\usepackage{float,stfloats}
\usepackage{array,booktabs,multirow}
\usepackage{ragged2e}
\usepackage[table]{xcolor}
\usepackage{tikz}
\usepackage[skins]{tcolorbox}
\usepackage[hidelinks]{hyperref}
\usepackage{cleveref}

\hypersetup{
    pdftitle={Mismatch Reveals Reliability: Robust Multi-View Learning against Test-Time View Noise},
    pdfauthor={Changhao He, Yanglin Feng, Peng Hu, Xi Peng},
    pdfkeywords={Multi-view Learning, Test-time View Noise, Reliability Estimation}
}

\newcommand{\bluecircnum}[1]{\tikz[baseline=(n.base)]\node (n) [
    circle,
    fill={rgb,255:red,78;green,172;blue,233},
    text=white,
    inner sep=0pt,
    minimum size=1.0em,
    font=\scriptsize
] {#1};}

\newtheorem{theorem}{Theorem}
\newtheorem{lemma}[theorem]{Lemma}
\newtheorem{proposition}[theorem]{Proposition}
\newtheorem{definition}{Definition}[section]

\newcommand{\eg}{\textit{e.g.}}
\newcommand{\ie}{\textit{i.e.}}

\Crefname{figure}{Fig.}{Figs.}

\newcommand{\panelcaption}[1]{\par\vspace{\abovecaptionskip}{\small #1\par}}

\newcommand{\best}[1]{\textbf{#1}}
\newcommand{\second}[1]{\underline{#1}}

\begin{document}

\title{Mismatch Reveals Reliability:
    Robust Multi-View Learning
    against Test-Time View Noise}

\author{Changhao He, Yanglin Feng, Peng Hu, Xi Peng

    \thanks{Changhao He and Yanglin Feng are with the College of Computer Science, Sichuan University,
        Chengdu, China.}
    \thanks{Peng Hu and Xi Peng are with the School of Artificial Intelligence, Sichuan University, Chengdu,
        China.}
    \thanks{Corresponding author: Peng Hu~(email: penghu.ml@gmail.com).}
}

\markboth{}{}

\IEEEtitleabstractindextext{
    \begin{abstract}
        \justifying
        Multi-view learning enhances predictive performance by integrating complementary information from
        multiple sources. However, real-world systems may encounter various forms of interference during
        operation, including view semantic mismatches and view quality degradation, \ie, test-time view noise.
        Learning to assess reliability across such disturbances is challenging because possible test-time
        noise cannot be exhaustively anticipated.
        To address this, we propose Mismatch Reveals Reliability (MRR), a framework that learns to estimate
        view reliability from controlled mismatches and can generalize to hybrid test-time noisy scenarios.
        Specifically, MRR constructs controlled correspondence perturbations by replacing selected views with
        observations from other labeled samples, revealing task-consistency targets through source-to-target
        label agreement without additional annotations. Guided by these targets, a contextual estimator learns
        view reliability from view-specific predictive distributions and cross-view prediction discrepancies,
        with distribution-matching and count losses supervising relative allocation and total mass,
        respectively.
        To regulate how strongly these estimates influence prediction, hesitation-aware adaptive fusion
        balances reliability-weighted and uniform aggregation using statistics of normalized reliability
        allocations.
        Our theoretical analysis establishes loss-driven reliability guarantees under correspondence
        perturbations and provides a local stability analysis of how the resulting reliability rankings can
        transfer to unseen quality degradation scenarios.
        Experiments on three types of multi-view benchmarks demonstrate that MRR achieves great robustness and
        superior performance across noisy correspondence, image corruption, text degradation, and a hybrid of
        them, supporting the use of controlled mismatches as a transferable source of reliability supervision.
        Code will be released upon acceptance.
    \end{abstract}

    \begin{IEEEkeywords}
        Multi-view Learning,
        Test-time View Noise,
        Reliability Estimation.
    \end{IEEEkeywords}
}

\IEEEaftertitletext{\vspace{-10pt}}
\maketitle

\section{Introduction}

\begin{figure*}[t]
    \centering
    \includegraphics[width=\textwidth]{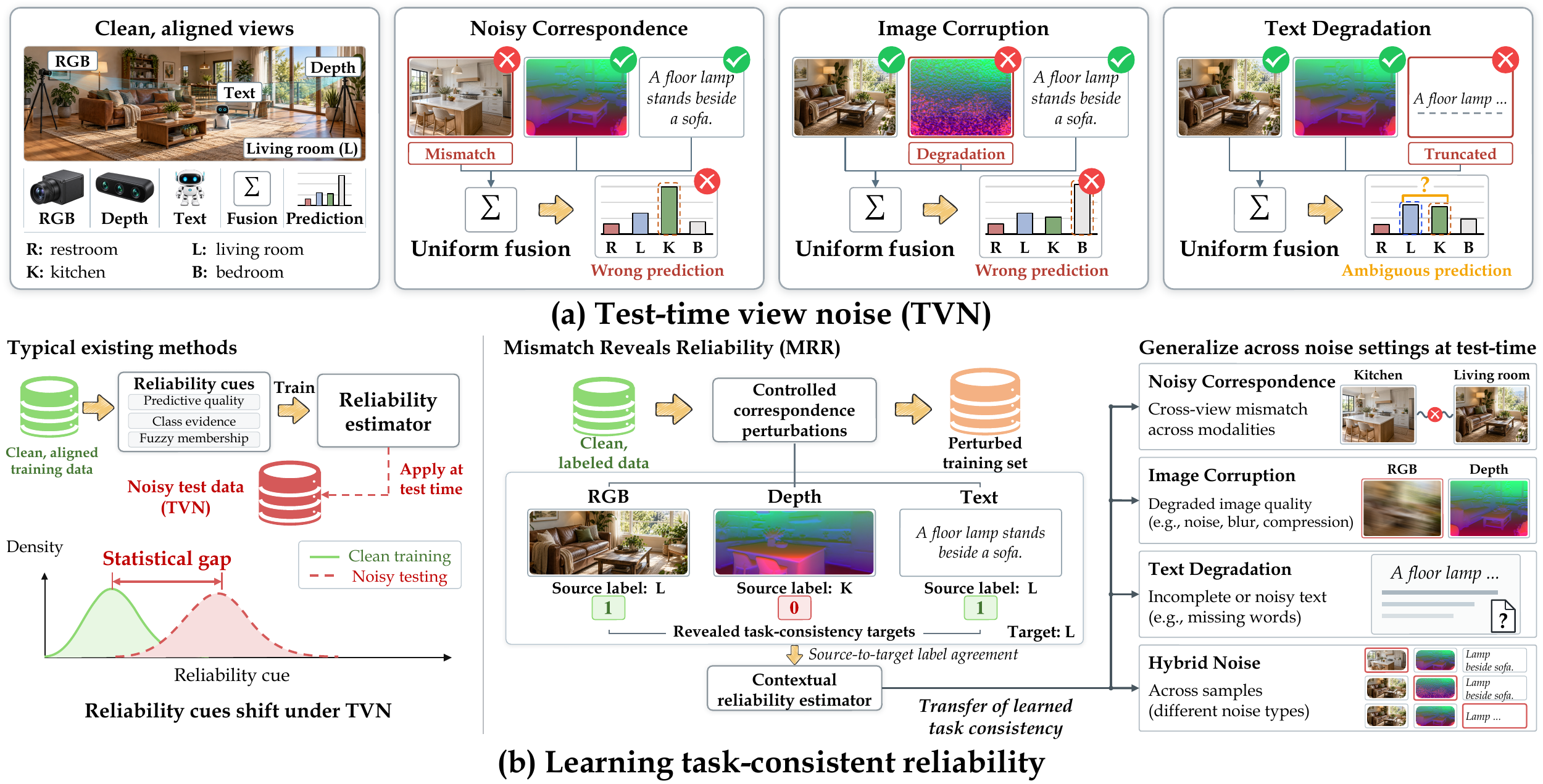}
    \caption{Test-time view noise (TVN) and reliability learning from controlled mismatches. (a) For a
        living-room sample, uniform fusion predicts the wrong class when the RGB view comes from a kitchen or
        the depth image is corrupted, and gives an ambiguous prediction when the text is truncated. (b)
        Existing methods typically use clean, aligned data to learn reliability cues, which may become
        misleading under test-time view noise. MRR reveals task-consistency supervision through controlled
        mismatches, supporting reliability estimation across diverse quality degradations without simulating
        them during reliability training.}
    \label{fig1}
\end{figure*}

\IEEEPARstart{M}{ulti}-view learning integrates complementary information from multiple views or modalities
and has become a common paradigm for visual recognition and multimodal
perception~\cite{cai2026multi,duan2026robust,dong2026incomplete}. In an ideal setting, all views of a sample
are correctly aligned and jointly describe the same underlying instance~\cite{li2026balanced,lin2026graph}.
However, after deployment, individual views may become unreliable due to sensor
asynchrony~\cite{he2024robust}, communication failures~\cite{liu2026learning}, or image
degradation~\cite{yang2024test}. As a result, a model may receive a set of views where some observations are
semantically mismatched~\cite{BML,li2025learning} or severely corrupted~\cite{QMF,PDF}, which we refer to as
\textit{Test-time View Noise (TVN)}, as illustrated in~\Cref{fig1}. Unlike conventional multi-view learning,
TVN requires not only exploiting complementary information across views but also assessing each view's
reliability and modulating their contributions under unknown test-time corruption.

Although a unified treatment of TVN is still developing, existing studies have made substantial progress in
handling unreliable views. For example, evidential approaches model class evidence and predictive uncertainty
to regulate the contributions of different views~\cite{sensoy2018evidential,shafer1992dempster}, improving
fusion when observations have unequal quality~\cite{TMC,TMCEK,TMLC}. However, a clear but semantically
mismatched view can still provide strong evidence for the wrong class, which can mislead fusion and compromise
robustness. To account for this, conflict-aware approaches incorporate cross-view disagreement~\cite{ECML} or
distinguish consistent from complementary evidence~\cite{CCML}, reducing the influence of conflicting
observations~\cite{GTMC-HOA}. Nevertheless, identifying conflict does not necessarily establish which side is
trustworthy, particularly when a valid but weakly informative view disagrees with a confident mismatch.
Recently, adaptive fusion methods have used predictive quality~\cite{QMF,PDF,bezirganyan2024multimodal} or
cross-view conflict~\cite{FUML} to assign explicit weights to individual views, thereby downweighting
unreliable views during fusion. Despite these advances, these methods learn to assess view reliability from
clean, aligned training data, where different views are assumed to describe the same target. Such training
provides limited direct supervision for determining which views remain trustworthy when reliable and
misleading observations coexist at test time. Consequently, the relationship between predictive confidence,
cross-view agreement, and view reliability established during training may break down under TVN settings.

To bridge this gap, we seek explicit supervision for reliability learning without enumerating possible
test-time degradations. Our key finding is that reliability learned from task-consistency supervision under
controlled noisy correspondence can transfer to diverse quality degradations.
Specifically, by replacing selected views with observations from other labeled samples while retaining the
original target, we create combinations in which each view's semantic consistency is known, \ie, same-class
replacements remain consistent with the target, whereas different-class replacements introduce plausible but
misleading evidence. These targets depend on source-to-target label agreement and are independent of the
classifier's current confidence, allowing a difficult but class-consistent view to remain a positive training
example. This provides explicit supervision for reliability learning under perturbed inputs without additional
reliability annotations or degradation-specific simulation.

Building on this insight, we propose \textbf{M}ismatch \textbf{R}eveals \textbf{R}eliability (\textbf{MRR}), a
framework that learns contextual view reliability and adapts its influence on fusion. Specifically, to
estimate a view's task consistency from the observations, a contextual estimator jointly processes
view-specific predictive distributions and cross-view prediction discrepancies. To learn both which views
deserve trust and how many remain task-consistent, we combine distribution-matching and count losses that
supervise the relative allocation and total mass of reliability scores, respectively. However, reliability
estimates can still be imperfect, and relying strongly on them during fusion may suppress useful evidence. We
therefore introduce hesitation-aware adaptive fusion, which uses scenario-level statistics of normalized
reliability allocations to balance reliability-weighted and uniform aggregation. After that, we further
analyze when the resulting reliability can transfer from noisy correspondence to quality degradation and
evaluate this on diverse test-time degradations. The main contributions of this work are summarized as
follows:
\begin{itemize}
    \item We formulate Test-time View Noise (TVN), a unified setting encompassing view-noisy correspondence
        and view quality degradation, where the corruption types and affected views are both unknown at
        inference time.

    \item We propose MRR, which combines contextual reliability learning with hesitation-aware adaptive fusion
        to determine which views to trust and how strongly the learned reliability should guide prediction.

    \item We provide theoretical guarantees for reliability recovery, ranking under correspondence
        perturbations, and analyze how these rankings transfer to quality degradation in the probability
        space.

    \item Extensive experiments on feature-vector, multi-view image, and RGB-depth-text benchmarks demonstrate
        the robustness and superiority of MRR in handling correspondence noise and quality degradations at
        test time, both separately and in hybrid settings.
\end{itemize}

\section{Related Work}

\subsection{Robust Multi-view Learning}

To support reliable classification in practical environments, recent studies have extended multi-view learning
beyond the assumption of complete, high-quality, and correctly aligned observations. When views are
missing~\cite{MMP2023,SimMLM}, task-relevant information can be recovered through view
completion~\cite{UIMC,EXOTIC2026} or transferred from complete-modality teachers through
distillation~\cite{MMANet,CorrKD}. Beyond missing views, quality degradation is a common practical issue even
when all views remain available, motivating robust representation learning through adversarial
training~\cite{NORMTR}, alignment under simulated perturbations~\cite{RML}, or uncertainty-guided
augmentation~\cite{EAU}. Additionally, noisy correspondence poses a subtle challenge, since a mismatched view
can remain high-quality and produce confident predictions for a class inconsistent with the
target~\cite{li2026robust}. To handle such conflicts, existing methods combine evidence averaging with
consistency regularization~\cite{ECML} or discount individual opinions according to cross-view
conflict~\cite{bezirganyan2024multimodal}.

However, robustness under a particular noise protocol does not by itself establish robustness to unknown
combinations of view noise at test time. Although some methods consider incomplete and noisy views
jointly~\cite{NIMNet,UVaT}, TVN concerns complete inputs in which correspondence mismatches and quality
degradations may occur separately or together, with unknown corruption types and affected views. This calls
for identifying trustworthy views and regulating their contributions to fusion, as exemplified by
FUML~\cite{FUML}, which combines fuzzy uncertainty with cross-view conflict to assign view-specific weights.
Nevertheless, it learns to assess reliability from clean, aligned samples, which provide limited direct
supervision for identifying task-consistent views when reliable and misleading observations coexist at test
time. In contrast, MRR derives explicit task-consistency targets from source-to-target label agreement under
controlled correspondence perturbations, allowing contextual reliability to be learned from disturbed
combinations and its influence on fusion to adapt across diverse noise scenarios.

\subsection{Uncertainty and Reliability Estimation}

Robust fusion under TVN calls for assigning appropriate weights to individual views, for which uncertainty and
reliability estimates provide useful guidance. For example, TMC~\cite{TMC} uses evidential deep learning to
parameterize Dirichlet distributions with view-specific class evidence~\cite{sensoy2018evidential} and
combines the resulting opinions through Dempster--Shafer fusion~\cite{shafer1992dempster}. Within this
evidential paradigm, ECML improves conflict handling through evidence averaging and consistency
regularization~\cite{ECML}, while CCML separates consistent and complementary evidence~\cite{CCML}. Related
extensions refine evidence modeling and aggregation through distribution-aware opinions~\cite{TMCEK} and
hierarchical opinion aggregation~\cite{GTMC-HOA}. To regulate view contributions directly at the prediction
level, dynamic fusion methods such as QMF and PDF derive explicit weights from predictive
signals~\cite{QMF,PDF}. Within this line of work, FUML~\cite{FUML} combines fuzzy uncertainty with cross-view
conflict, allowing the weights to reflect both view-specific ambiguity and disagreement among views.

On the other hand, BML~\cite{BML} extends reliability learning beyond clean, aligned samples through in-place
correspondence bootstrapping, which reveals direct supervision for identifying task-consistent views without
additional annotations. Building on this supervision principle, MRR differs from BML in three aspects. First,
we study how noisy correspondence supervision transfers to quality degradation within TVN, where mismatches
and degradations may occur separately or together. Second, we move from view-specific reliability estimators
with pointwise binary supervision to joint contextual estimation from predictive distributions and cross-view
discrepancies. Distribution-matching and count losses couple supervision across views and separately constrain
the relative allocation and total mass of reliability scores, providing explicit control over both trust
allocation and the estimated number of task-consistent views. Third, we introduce hesitation-aware adaptive
fusion, which uses scenario-level statistics of normalized reliability allocations to regulate the balance
between reliability-weighted and uniform aggregation, thereby adapting the influence of estimated reliability
across test scenarios.

\begin{figure*}[t]
    \centering
    \includegraphics[width=1.0\linewidth]{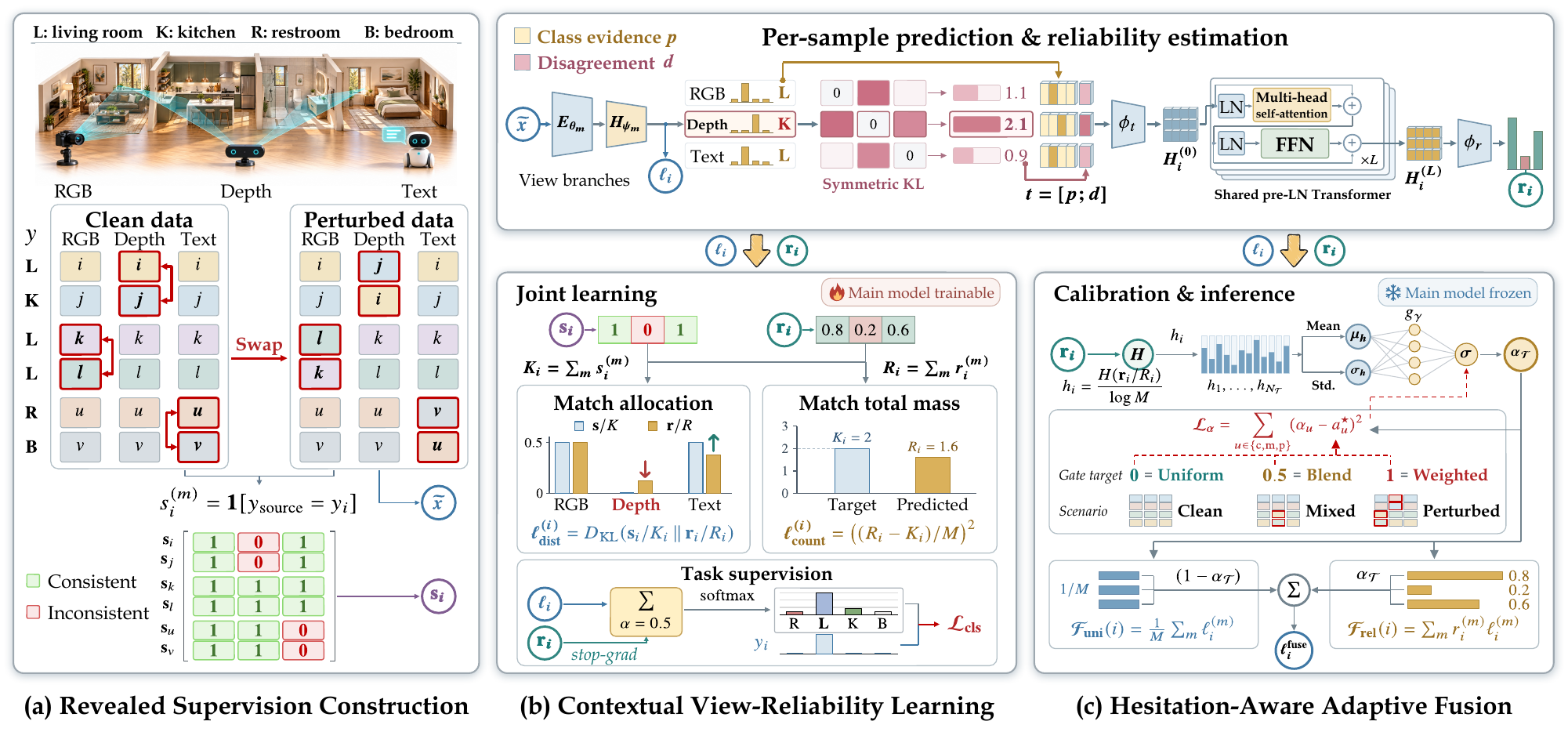}
    \caption{\textbf{Overview of Mismatch Reveals Reliability (MRR)}. (a) We swap selected views between
        training samples and compare source and target labels to construct the revealed supervision. (b) A
        shared Transformer estimates view reliability from per-view class probabilities and cross-view
        disagreement, and the distribution loss supervises the relative weights, while the count loss matches
        the sum of the reliability scores to the number of task-consistent views. (c) We calibrate the gate
        with targets of $0$ (uniform fusion) for clean batches, $0.5$ (an equal blend of the two fusion rules)
        for mixed batches, and $1$ (reliability-weighted fusion) for perturbed batches.
        At test time, for each test scenario, the gate predicts a continuous fusion coefficient
        $\alpha_{\mathcal{T}}$ from the mean and standard deviation of per-sample reliability entropies.}
    \label{fig:framework}
\end{figure*}

\section{Method}
\label{sec:method}

\Cref{fig:framework} shows how MRR learns to estimate view reliability from controlled mismatches and uses
these estimates to guide fusion.

\subsection{Preliminaries}
\label{sec:problem-formulation}

To begin with, we consider a multi-view learning problem with $M$ views. The training set is denoted by
$\mathcal{D}=\{(x_i^{(1)},\ldots,x_i^{(M)},y_i)\}_{i=1}^{N_{\mathcal{D}}}$, where $x_i^{(m)}$ is the $m$-th
view of sample $i$ and $y_i\in\{1,\ldots,C\}$ is its class label. In practical deployment, the views observed
at test time may be affected by an unknown noise process. Accordingly, the model is evaluated on
\begin{equation}
    \mathcal{T}^{\mathcal{N}} =
        \left\{ \left( \widetilde{x}_i^{(1)},\ldots,\widetilde{x}_i^{(M)},y_i \right) \right\}_{i=1}^{N_{\mathcal{T}}},
\end{equation}
where $\mathcal{N}$ denotes the unknown test-time view-noise process. We formalize the considered noise
setting as follows:
\begin{definition}[\textbf{Test-time View Noise}]
    \label{definition3.1}
    Let $\mathbf{z}_i=(z_i^{(1)},\ldots,z_i^{(M)})\in\{0,1\}^{M}$ denote the latent reliability state of
    sample $i$, where $z_i^{(m)}=1$ indicates that view $m$ remains trustworthy and $z_i^{(m)}=0$ indicates
    that it is corrupted. An individual test sample $i$ is said to suffer test-time view noise if
    \begin{equation}
        1\leq \sum_{m=1}^{M}(1-z_i^{(m)}) \leq \left\lfloor\frac{M}{2}\right\rfloor .
    \end{equation}

    Thus, at least one view is corrupted, while at least $\lceil M/2\rceil$ views remain trustworthy.
    Test-time view noise may arise from semantic-correspondence noise, which replaces a view with an
    observation from another instance, or from degradation noise, which transforms the original view. The
    specific noise type, corrupted-view subset, and corruption realization are unobserved at test time.
\end{definition}

In the context of multi-view learning, our goal is to learn a predictor that maps the observed views to the
corresponding class label.
Specifically, for each view, a view-specific feature extractor $E_{\theta_m}$ followed by a classification
head $H_{\psi_m}$ first produces a logit vector $\ell_i^{(m)}$ as follows:
\begin{equation}
    \ell_i^{(m)} = H_{\psi_m}\!\left[E_{\theta_m}\!\left(\widetilde{x}_i^{(m)}\right)\right]
        \in\mathbb{R}^{C}, \quad m=1,\ldots,M,
\end{equation}

Let $\mathbf{r}_i=(r_i^{(1)},\ldots,r_i^{(M)})$ denote the estimated
view-reliability vector. A reliability-aware fusion operator
$\mathcal{F}$ combines the per-view logits and reliability estimates into
fused logits, and the final prediction is:
\begin{equation}
    \widehat{y}_i = \arg\max_{c\in\{1,\ldots,C\}}
        \left[\mathcal{F} \left( \{\ell_i^{(m)},r_i^{(m)}\}_{m=1}^{M} \right)\right]_c.
\end{equation}

Obviously, the estimated reliabilities determine the relative contribution of the views in the final
prediction, which are specified in the following subsections.

\subsection{Revealed Supervision Construction}
\label{sec:revealed-supervision}

Learning view reliability requires training evidence that distinguishes views consistent with the target task
from those that are not. Although class labels supervise sample-level predictions, they do not directly
indicate how individual views should be weighted under disturbances. To tackle this, we seek explicit
view-level supervision that captures task consistency without assuming a predefined set of test-time noise
types.

Specifically, let $\mathcal{I}=\{1,\ldots,N_{\mathcal{D}}\}$ denote the set of all training sample indices.
For each sample $i\in\mathcal{I}$, we select on the fly a subset of views
$\mathcal{P}_i\subseteq\{1,\ldots,M\}$ for correspondence perturbation, with
$|\mathcal{P}_i|=\lfloor M/2\rfloor$. The remaining views, denoted by $\mathcal{G}_i$, retain their original
correspondence. After that, for each view $m$, we randomly permute the observations among samples selected for
perturbation of that view, as illustrated by the pairwise swaps in \Cref{fig:framework}(a). For each sample
$i$, let $j_m$ denote the source index of the $m$-th observed view, such that
$\widetilde{x}_i^{(m)}=x_{j_m}^{(m)}$, with $j_m=i$ for $m\in\mathcal{G}_i$.
Because the source label $y_{j_m}$ remains known, each observed view can be assigned a revealed
task-consistency target as follows:
\begin{equation}
    s_i^{(m)} = \mathbf{1}\!\left(y_{j_m}=y_i\right), \qquad m=1,\ldots,M.
\end{equation}
Here, $\mathbf{1}(\cdot)$ is the indicator function, so $s_i^{(m)}=1$ when the source and target labels agree
and $s_i^{(m)}=0$ otherwise.
The resulting supervision vector $\mathbf{s}_i=(s_i^{(1)},\ldots,s_i^{(M)})$ guides the subsequent contextual
reliability learning toward task relevance rather than merely identifying whether a view was replaced.

\subsection{Contextual View-Reliability Learning}
\label{sec:reliability-estimation}

The revealed signal constructed in Sec.~\ref{sec:revealed-supervision} specifies which views are
task-consistent under a particular mismatch realization. To make this supervision useful at inference time, we
learn a sample-dependent reliability estimator that predicts the reliability of each view from the model's
observable outputs.

Specifically, each view produces a predictive distribution $p_i^{(m)}=\operatorname{softmax}(\ell_i^{(m)})$,
which summarizes its class evidence. However, a confident prediction does not necessarily imply that the view
is reliable, as a semantically mismatched view may still be clean and easy to classify. Therefore, we augment
the predictive distribution with a relational discrepancy $d_i^{(m)}$ that quantifies how strongly the
prediction of one view deviates from those of the remaining views:
\begin{equation}
    \resizebox{\linewidth}{!}{$\displaystyle
        d_i^{(m)} = \frac{1}{M-1} \sum_{\substack{v=1\\v\neq m}}^{M}
        \left[
            D_{\mathrm{KL}}\!\left(p_i^{(m)}\middle\|p_i^{(v)}\right)
            + D_{\mathrm{KL}}\!\left(p_i^{(v)}\middle\|p_i^{(m)}\right)
        \right].
    $}
    \label{eq:relational-discrepancy}
\end{equation}
where $D_{\mathrm{KL}}$ denotes the Kullback–Leibler (KL) divergence operator. Then we concatenate the
predictive distribution and relational discrepancy into a view token as follows:
\begin{equation}
    t_i^{(m)} = \left[ p_i^{(m)};d_i^{(m)} \right].
\end{equation}

After that, a learned projection $\phi_t$ maps each token to a shared embedding space, then the stacked
results are as follows:
\begin{equation}
    H_i^{(0)} = \left[ \phi_t(t_i^{(1)}),\ldots,\phi_t(t_i^{(M)}) \right]^{\top}.
\end{equation}

Passing these tokens through an $L$-layer Transformer encoder produces contextual tokens
$H_i^{(L)}=\operatorname{TrEnc}_{\phi}(H_i^{(0)})$, where self-attention allows each view token to interact
with all view tokens, so its representation incorporates the predictive and relational evidence of the
complete multi-view sample. After that, let $H_{i,m}^{(L)}$ denote the $m$-th row of $H_i^{(L)}$, the
reliability score of view $m$ is computed as:
\begin{equation}
    r_i^{(m)} = \sigma\!\left( \phi_r\!\left(H_{i,m}^{(L)}\right) \right), \qquad m=1,\ldots,M,
\end{equation}
where $\phi_r$ is a learned scalar-valued prediction head and $\sigma$ is the sigmoid function. We denote the
predicted reliability vector by $\mathbf{r}_i=(r_i^{(1)},\ldots,r_i^{(M)})\in(0,1)^M$. To supervise
$\mathbf{r}_i$, let $R_i=\sum_{m=1}^{M}r_i^{(m)}$ denote the total predicted reliability mass and
$K_i=\sum_{m=1}^{M}s_i^{(m)}$ the number of revealed task-consistent views, we align their relative
reliability allocations using a distribution loss as follows:
\begin{equation}
    \mathcal{L}_{\mathrm{dist}} = \frac{1}{N_{\mathcal{D}}} \sum_{i=1}^{N_{\mathcal{D}}}
        D_{\mathrm{KL}} \left( \frac{\mathbf{s}_i}{K_i} \middle\| \frac{\mathbf{r}_i}{R_i} \right),
    \label{eq:distribution-supervision}
\end{equation}
which aligns the normalized predicted reliability with the revealed task-consistency pattern. The following
lemma quantifies its control over the reliability mass assigned to revealed task-inconsistent views.

\begin{lemma}
    \label{lem:unreliable-mass}
    Let
    $\mathcal{T}_i=\{m\in \{1,\ldots,M\}|s_i^{(m)}=1\}$ denote the revealed task-consistent views and
    $\mathcal{U}_i=\{m\in \{1,\ldots,M\}|s_i^{(m)}=0\}$ the revealed task-inconsistent views.
    Define the normalized distributions $\boldsymbol{\pi}_i=\mathbf{r}_i/R_i$ and
    $\mathbf{q}_i=\mathbf{s}_i/K_i$. For the per-sample distribution loss
    $\ell_{\mathrm{dist}}^{(i)}=D_{\mathrm{KL}} \left( \mathbf{q}_i \middle\| \boldsymbol{\pi}_i \right)$, the
    reliability mass assigned to $\mathcal{U}_i$ satisfies
    \begin{equation}
        \sum_{m\in\mathcal{U}_i}\pi_i^{(m)}
            \leq 1-\exp\!\left( -\ell_{\mathrm{dist}}^{(i)} \right)
            \leq \ell_{\mathrm{dist}}^{(i)}.
    \end{equation}
\end{lemma}

Although the distribution loss constrains the relative allocation of reliability, it is invariant to positive
sample-wise rescaling of $\mathbf{r}_i$. In particular, on the closed domain $[0,1]^M$, every vector
$\mathbf{r}_i=c_i\mathbf{s}_i$ with $0<c_i\leq1$ has the same normalized distribution as $\mathbf{s}_i$. We
resolve this scale ambiguity with the count loss, which calibrates the total predicted reliability mass to the
number of revealed task-consistent views:
\begin{equation}
    \mathcal{L}_{\mathrm{count}} = \frac{1}{N_{\mathcal{D}}} \sum_{i=1}^{N_{\mathcal{D}}}
        \left( \frac{R_i-K_i}{M} \right)^2.
\end{equation}

The joint effect of the two losses is given by the following proposition.

\begin{proposition}
    \label{prop:reliability-recovery}
    For sample $i$, let
    $\ell_{\mathrm{count}}^{(i)} = \left( \frac{R_i-K_i}{M} \right)^2$, then
    \begin{equation}
        \left\| \mathbf{r}_i-\mathbf{s}_i \right\|_1
            \leq M\sqrt{\ell_{\mathrm{count}}^{(i)}} + K_i\sqrt{ 2\ell_{\mathrm{dist}}^{(i)} }.
    \end{equation}

    Moreover, on the closed domain $\mathbf{r}_i\in[0,1]^M$, with $K_i>0$ and $R_i>0$,
    \begin{equation}
        \ell_{\mathrm{dist}}^{(i)} = \ell_{\mathrm{count}}^{(i)} = 0
            \quad\Longleftrightarrow\quad \mathbf{r}_i=\mathbf{s}_i.
    \end{equation}

    For the sigmoid scores $\mathbf r_i\in(0,1)^M$, take two views $a,b$ with $s_i^{(a)}=1$ and $s_i^{(b)}=0$.
    Let $B_i$ denote the upper bound on $\|\mathbf r_i-\mathbf s_i\|_1$ above. Their scores satisfy
    \begin{equation}
        \begin{aligned}
            K_i\ell_{\mathrm{dist}}^{(i)} &\geq \log\!\left(1+r_i^{(b)}/r_i^{(a)}\right),\\
            r_i^{(a)}-r_i^{(b)} &\geq 1-B_i .
        \end{aligned}
        \label{eq:revealed-pair-order}
    \end{equation}
    Thus $K_i\ell_{\mathrm{dist}}^{(i)}<\log 2$ guarantees that every revealed task-consistent view ranks
    above every revealed task-inconsistent view in sample $i$.
\end{proposition}

The distribution loss controls the relative scores, while the count loss fixes their scale.
Lemma~\ref{lem:unreliable-mass} and Proposition~\ref{prop:reliability-recovery} also apply to individual test
samples with noisy correspondence. If $K_i\ell_{\mathrm{dist}}^{(i)}<\log 2$ on a test sample, its
task-consistent views all outrank its task-inconsistent views. Both proofs are in Sec.~\ref{sec:supp-reliability-proofs} of the supplementary
material.

\subsection{Hesitation-Aware Adaptive Fusion}
\label{sec:adaptive-fusion}

The reliability estimator in Sec.~\ref{sec:reliability-estimation} assigns a reliability score to each view,
enabling corrupted views to be downweighted during fusion. However, it may not always distinguish the views
decisively. Full reliability-guided fusion can magnify estimation errors, whereas uniform fusion is more
conservative but cannot suppress corrupted views. We therefore interpolate between the two strategies:
\begin{equation}
    \mathcal{F}_{\mathrm{uni}}(i) = \frac{1}{M} \sum_{m=1}^{M}\ell_i^{(m)},
        \qquad \mathcal{F}_{\mathrm{rel}}(i) = \sum_{m=1}^{M}r_i^{(m)}\ell_i^{(m)}.
\end{equation}

Then the fused logits are computed as:
\begin{equation}
    \ell_i^{\mathrm{fuse}} = (1-\alpha_{\mathcal{T}})\mathcal{F}_{\mathrm{uni}}(i)
        + \alpha_{\mathcal{T}}\mathcal{F}_{\mathrm{rel}}(i),
\end{equation}
where $\alpha_{\mathcal{T}}\in[0,1]$ controls the reliance on reliability-guided fusion. To quantify the
estimator's hesitation, we compute the entropy of its normalized reliability allocation for each sample:
\begin{equation}
    h_i = -\frac{1}{\log M} \sum_{m=1}^{M} \frac{r_i^{(m)}}{R_i} \log\frac{r_i^{(m)}}{R_i},
        \qquad i=1,\ldots,N_{\mathcal{T}},
\end{equation}
where $R_i=\sum_{m=1}^{M}r_i^{(m)}$ as defined in Sec.~\ref{sec:reliability-estimation}, and a large $h_i$
indicates an allocation close to uniform and hence a hesitant estimate. In this way, the mean and population
standard deviation of these entropies serve as a proxy for the hesitation:
\begin{equation}
    \zeta_{\mathcal{T}} = \left[\bar{h}_{\mathcal{T}},
        \sqrt{ \frac{1}{N_{\mathcal{T}}}
        \sum_{i=1}^{N_{\mathcal{T}}} \left(h_i-\bar{h}_{\mathcal{T}}\right)^2
        }\right],
    \label{eq:reliability-uncertainty}
\end{equation}
where $\bar{h}_{\mathcal{T}} = \frac{1}{N_{\mathcal{T}}} \sum_{i=1}^{N_{\mathcal{T}}}h_i$, and we use these
statistics to predict the fusion coefficient:
\begin{equation}
    \alpha_{\mathcal{T}} = \sigma\!\left( g_{\gamma}(\zeta_{\mathcal{T}}) \right),
\end{equation}
where $g_{\gamma}$ is a small multilayer perceptron and $\sigma$ is the sigmoid function.

With the main model fixed, we learn this mapping using the correspondence-perturbation construction in
Sec.~\ref{sec:revealed-supervision} and form three calibration sets: \bluecircnum{1}
$\mathcal{D}_{\mathrm{c}}$ contains no perturbed samples, \bluecircnum{2} $\mathcal{D}_{\mathrm{m}}$ contains
an equal mixture of clean and perturbed samples, and \bluecircnum{3} $\mathcal{D}_{\mathrm{p}}$ contains
perturbed samples only. Their revealed signals provide ordered supervision for the fusion strength, \ie,
selective fusion should be used more strongly as perturbed correspondences become more prevalent. Let
$\zeta_{\mathrm{c}}$, $\zeta_{\mathrm{m}}$, and $\zeta_{\mathrm{p}}$ denote the respective hesitation
statistics. Accordingly, we use
$(a_{\mathrm{c}}^{\star},a_{\mathrm{m}}^{\star},a_{\mathrm{p}}^{\star})= (0,0.5,1)$ as calibration anchors for
increasing reliance on reliability-guided fusion and minimize
\begin{equation}
    \mathcal{L}_{\alpha} = \sum_{u\in\{\mathrm{c},\mathrm{m},\mathrm{p}\}}
        \left( \sigma\!\left(g_{\gamma}(\zeta_u)\right)-a_u^{\star} \right)^2.
\end{equation}

At test time, $\alpha_{\mathcal{T}}$ is predicted from the observable reliability statistics in
Eq.~(\ref{eq:reliability-uncertainty}) alone and the revealed supervision is not required.

\subsection{Transfer of Reliability Rankings from Mismatch to Degradation}
\label{sec:reliability-ranking-transfer}

We examine why reliability rankings learned from controlled mismatches transfer to unseen quality
degradations. In Sec.~\ref{sec:reliability-estimation}, the contextual reliability estimator maps each
sample's probability-discrepancy token matrix
$\mathbf{T}_i=[t_i^{(1)},\ldots,t_i^{(M)}]^{\top}\in\mathbb{R}^{M\times(C+1)}$ to reliability scores
$\mathbf{r}_i=f_{\phi}(\mathbf{T}_i)$.

\begin{proposition}[Local ranking transfer in the token space]
    \label{prop:ranking-transfer}
    Let $S(p,q)=D_{\mathrm{KL}}(p\|q)+D_{\mathrm{KL}}(q\|p)$. For any multi-view sample and distinct views
    $a,b$, the relational discrepancy difference $\Delta_{ab}=d^{(b)}-d^{(a)}$ from
    Eq.~(\ref{eq:relational-discrepancy}) satisfies
    \begin{equation}
        \Delta_{ab} =\frac{1}{M-1}\sum_{v\neq a,b}\Big(S\!\big(p^{(b)},p^{(v)}\big)-S\!\big(p^{(a)},p^{(v)}\big)\Big).
        \label{eq:skl-separation}
    \end{equation}
    Moreover, if $f_{\phi}$ is $L$-Lipschitz (\ie,
    $\|f_{\phi}(\mathbf{T})-f_{\phi}(\mathbf{T}')\|_{\infty}\le L\|\mathbf{T}-\mathbf{T}'\|_{F}$), then for
    any degraded test instance $D$ and any noisy-correspondence sample $I$ with $s_I^{(a)}=1$, $s_I^{(b)}=0$,
    and bound $B_I$ from Proposition~\ref{prop:reliability-recovery},
    \begin{equation}
        r_D^{(a)}-r_D^{(b)} \ge 1-B_I-2L\,\|\mathbf{T}_D-\mathbf{T}_I\|_{F}.
        \label{eq:token-transfer-bound}
    \end{equation}
    Thus $r_D^{(a)}>r_D^{(b)}$ holds whenever $2L\|\mathbf{T}_D-\mathbf{T}_I\|_{F}<1-B_I$.
\end{proposition}

By Eq.~(\ref{eq:skl-separation}), both mismatches and degradations (wrong-class shifts or uniform collapse)
strictly yield $d_D^{(b)}>d_D^{(a)}$ when a single view is corrupted (provided
$S(p_D^{(a)},p_D^{(v)})<S(p_D^{(b)},p_D^{(v)})$ for the other clean views) or when $K>M/2$ clean views share a
prediction $p$ and the remaining $M-K$ views collapse identically to $q\neq p$. Under even splits or
mixed-severity multi-view corruptions, $d_D^{(b)}>d_D^{(a)}$ is not universally guaranteed, so
$t_D^{(m)}=[p_D^{(m)};d_D^{(m)}]$ retains $p_D^{(m)}$ alongside $d_D^{(m)}$.
Eq.~(\ref{eq:token-transfer-bound}) then characterizes local ranking stability, \ie, whenever $\mathbf{T}_D$
lies near a low-loss mismatch reference $\mathbf{T}_I$, the margin $1-B_I$ transfers and reduces the degraded
view's fusion weight for $\alpha_{\mathcal{T}}>0$. See Sec.~\ref{sec:supp-proof-prop3} of the supplementary material for the proof
and details.

\section{Experiments}

\subsection{Datasets}

To comprehensively evaluate the robustness of MRR against test-time view noise, we conduct experiments on
three types of multi-view datasets. First, we use 10 widely-used feature-vector datasets spanning
objects~\cite{fei2004learning}, plants~\cite{mallah2013plant}, remote-sensing~\cite{yang2010bag}, natural
scenes~\cite{lazebnik2006beyond}, videos~\cite{jiang2011consumer}, clothing~\cite{xiao2017fashion},
handwritten digits~\cite{uci1998multiplefeatures}, web images~\cite{chua2009nuswide},
animals~\cite{lampert2009learning}, and faces~\cite{wolf2011face}. Detailed statistics and descriptions of
these datasets are provided in Sec.~\ref{sec:feature-data} of the supplementary material.
Second, we use FG3D~\cite{liu2021fg3d}, a fine-grained 3D shape benchmark consisting of three object
categories, \ie, Airplane (4,173 shapes, 13 fine-grained classes), Car (8,325 shapes, 20 fine-grained
classes), and Chair (13,054 shapes, 33 fine-grained classes), where each shape is rendered at $30^\circ$
azimuth intervals. We retain the official data splits and use four approximately orthogonal views at
$0^\circ$, $90^\circ$, $180^\circ$, and $270^\circ$.
Third, following~\cite{BML}, we use SUN R-D-T, a 19-class multi-view scene recognition dataset based on SUN
RGB-D~\cite{song2015sunrgbd,SUN1,SUN2,SUN3}. It contains 9,504 scenes, each represented by a RGB image, a
depth image, and a natural-language description generated by Qwen3-VL-32B~\cite{QWEN3}.
We report accuracy on the feature-vector datasets, and additionally report Macro-F1 score on the
class-imbalanced FG3D and SUN R-D-T.

\subsection{Implementation Details}

We first jointly train the view encoders, classification heads, and contextual view-reliability learner using
$\mathcal{L}_{\mathrm{main}} = \mathcal{L}_{\mathrm{cls}} + \lambda_w(\mathcal{L}_{\mathrm{dist}} + \mathcal{L}_{\mathrm{count}})$,
where $\mathcal{L}_{\mathrm{cls}}$ denotes the mean cross-entropy between the fused predictions on the
perturbed samples and their original labels $y_i$, and $\lambda_w$ is set to $1$, $20$, and $0.1$ for the
feature-vector datasets, SUN R-D-T, and FG3D, respectively. After that, we freeze the main model and optimize
$g_{\gamma}$ using $\mathcal{L}_{\alpha}$ defined in~\Cref{sec:adaptive-fusion}. For the feature-vector
datasets, each view is encoded by an independent four-layer MLP, with batch normalization, ReLU, and dropout
applied to the first three layers. On the other hand, we adopt a DINOv3 ViT-B/16
encoder~\cite{simeoni2025dinov3} pretrained on LVD-1689M for FG3D, and employ a CLIP ViT-B/32
encoder~\cite{radford2021clip} pretrained on LAION-2B~\cite{schuhmann2022laion5b} for SUN R-D-T. The encoder
learning rate is set to $2\times10^{-3}$ for the feature-vector datasets and $10^{-5}$ for FG3D and SUN R-D-T,
while other modules use a learning rate of $10^{-3}$. All components are optimized using AdamW with a weight
decay of $10^{-2}$ and cosine learning-rate annealing. The feature-vector datasets, SUN R-D-T, and FG3D are
trained for $200$, $100$, and $30$ epochs with batch sizes of $1{,}024$, $128$, and $32$, respectively.

\begin{table*}[!t]
    \centering
    \caption{
        Test-time view noisy correspondence results on multi-view feature-vector datasets across 0\%, 50\%,
        and 100\% noise rates.
    }
    \vspace{-2mm}
    \label{tab:multi-view-tnc}
    \resizebox{\textwidth}{!}{\renewcommand{\arraystretch}{1.0}
        \setlength{\tabcolsep}{2.5pt}
        \begin{tabular}{@{}c|l|*{10}{w{c}{0.95cm}}|w{c}{0.95cm}@{}}
            \specialrule{1.0pt}{0pt}{2.0pt}
            \textbf{Noise} & \textbf{Method} & \textbf{Caltech} & \textbf{Leaves} & \textbf{HW} & \textbf{LandUse} & \textbf{Scene} & \textbf{CCV} & \textbf{Fashion} & \textbf{NUS} & \textbf{AWA} & \textbf{YTF} & \textbf{AVG.} \\
            \specialrule{0.5pt}{0.5pt}{0.5pt}
            \specialrule{0.5pt}{0.5pt}{0.5pt}
            \multirow{13}{*}{0\%} & TMC~\cite{TMC}~(ICLR'21) & 95.96 & 95.59 & 97.55 & 46.14 & 72.47 & 44.58 & 96.07 & 39.72 & 36.87 & 75.44 & 70.04 \\
            & UIMC~\cite{UIMC}~(CVPR'23) & 97.29 & 93.94 & 98.10 & 49.90 & 73.61 & 45.48 & 98.25 & 41.27 & 35.95 & 81.95 & 71.57 \\
            & ECML~\cite{ECML}~(AAAI'24) & 96.25 & 93.47 & 97.22 & 44.64 & 70.45 & 42.59 & 95.43 & 35.34 & 32.93 & 52.52 & 66.08 \\
            & CCML~\cite{CCML}~(ACM MM'24) & 95.79 & 96.81 & 97.38 & 41.38 & 71.56 & 43.62 & 95.66 & 38.04 & 31.46 & 40.36 & 65.21 \\
            & MAMC~\cite{MAMC}~(ICLR'25) & 97.82 & 89.88 & 98.90 & 71.67 & 80.71 & 54.66 & 98.53 & 45.84 & 32.15 & 87.18 & 75.73 \\
            & ETF~\cite{ETF}~(ICML'25) & 96.47 & 98.44 & 97.40 & 46.09 & 75.27 & 48.40 & 96.78 & 45.98 & \second{48.38} & 83.02 & 73.62 \\
            & TMCEK~\cite{TMCEK}~(ICML'25) & 96.18 & 93.53 & 97.30 & 45.10 & 71.04 & 42.90 & 94.53 & 35.40 & 33.70 & 53.69 & 66.34 \\
            & FUML~\cite{FUML}~(ICML'25) & 95.29 & 99.28 & 98.45 & 74.95 & 78.92 & 47.38 & 98.09 & 47.14 & 38.30 & 83.10 & 76.09 \\
            & RML~\cite{RML}~(ICCV'25) & 95.54 & 97.03 & 98.20 & 75.40 & 78.06 & 47.50 & 98.66 & 44.00 & 41.58 & 88.72 & 76.47 \\
            & GTMC-HOA~\cite{GTMC-HOA}~(TMM'26) & 97.28 & 97.94 & 98.08 & 63.93 & 77.89 & 49.85 & 97.55 & 42.61 & 36.07 & 84.13 & 74.53 \\
            & TMLC~\cite{TMLC}~(AAAI'26) & 96.39 & 95.12 & 98.00 & 48.83 & 71.76 & 44.98 & 95.84 & 29.43 & 31.11 & 53.05 & 66.45 \\
            & BML~\cite{BML}~(CVPR'26) & \second{98.11} & \second{99.75} & \second{99.03} & \second{81.43} & \best{83.92} & \second{59.56} & \second{98.85} & \second{51.91} & \best{48.90} & \best{89.72} & \second{81.12} \\
            & \textbf{MRR (Ours)} & \best{98.18} & \best{99.81} & \best{99.10} & \best{82.40} & \second{83.61} & \best{59.57} & \best{98.90} & \best{52.57} & 47.86 & \second{89.66} & \best{81.17} \\
            \specialrule{0.5pt}{0pt}{0pt}
            \multirow{13}{*}{50\%} & TMC~\cite{TMC}~(ICLR'21) & 87.07 & 79.69 & 83.42 & 39.62 & 61.83 & 38.92 & 84.11 & 34.51 & 28.98 & 63.48 & 60.16 \\
            & UIMC~\cite{UIMC}~(CVPR'23) & 92.96 & 78.09 & 88.75 & 42.43 & 63.55 & 39.68 & 91.43 & 35.62 & 28.68 & 68.72 & 62.99 \\
            & ECML~\cite{ECML}~(AAAI'24) & 83.25 & 77.69 & 81.20 & 38.69 & 60.33 & 37.62 & 82.34 & 31.26 & 26.06 & 45.79 & 56.42 \\
            & CCML~\cite{CCML}~(ACM MM'24) & 82.14 & 78.88 & 79.12 & 34.88 & 60.80 & 37.23 & 83.07 & 32.45 & 24.14 & 35.81 & 54.85 \\
            & MAMC~\cite{MAMC}~(ICLR'25) & 96.36 & 73.69 & 96.47 & 62.93 & 74.06 & 46.87 & 95.66 & 38.58 & 21.84 & 76.39 & 68.28 \\
            & ETF~\cite{ETF}~(ICML'25) & 86.47 & 78.72 & 81.57 & 38.98 & 63.23 & 41.67 & 88.27 & 38.26 & 36.94 & 68.97 & 62.31 \\
            & TMCEK~\cite{TMCEK}~(ICML'25) & 83.54 & 77.62 & 79.53 & 38.86 & 60.70 & 37.70 & 82.03 & 31.27 & 26.63 & 46.57 & 56.45 \\
            & FUML~\cite{FUML}~(ICML'25) & 85.46 & 94.25 & 95.35 & 68.29 & 74.10 & 41.97 & 95.25 & 42.72 & 31.28 & 73.98 & 70.27 \\
            & RML~\cite{RML}~(ICCV'25) & 86.00 & 86.16 & 87.97 & 66.26 & 69.25 & 41.47 & 90.87 & 37.48 & 32.68 & 76.06 & 67.42 \\
            & GTMC-HOA~\cite{GTMC-HOA}~(TMM'26) & 82.86 & 72.72 & 79.33 & 51.88 & 65.33 & 41.50 & 87.48 & 35.07 & 26.91 & 69.68 & 61.28 \\
            & TMLC~\cite{TMLC}~(AAAI'26) & 89.39 & 79.53 & 88.80 & 41.52 & 61.24 & 39.11 & 82.75 & 25.19 & 25.22 & 44.49 & 57.72 \\
            & BML~\cite{BML}~(CVPR'26) & \second{96.79} & \second{96.16} & \second{97.28} & \second{75.62} & \second{79.25} & \second{51.73} & \second{96.24} & \second{45.99} & \best{40.52} & \second{84.12} & \second{76.37} \\
            & \textbf{MRR (Ours)} & \best{97.18} & \best{97.28} & \best{97.65} & \best{76.69} & \best{79.28} & \best{52.86} & \best{96.62} & \best{47.44} & \second{40.30} & \best{84.36} & \best{76.96} \\
            \specialrule{0.5pt}{0pt}{0pt}
            \multirow{13}{*}{100\%} & TMC~\cite{TMC}~(ICLR'21) & 77.43 & 61.78 & 67.35 & 33.50 & 51.71 & 33.12 & 72.00 & 29.56 & 21.39 & 51.64 & 49.95 \\
            & UIMC~\cite{UIMC}~(CVPR'23) & 88.71 & 60.78 & 78.05 & 34.90 & 53.60 & 34.04 & 84.99 & 29.86 & 21.53 & 55.61 & 54.21 \\
            & ECML~\cite{ECML}~(AAAI'24) & 68.11 & 59.91 & 64.28 & 32.48 & 51.01 & 31.99 & 68.60 & 27.44 & 19.17 & 38.99 & 46.20 \\
            & CCML~\cite{CCML}~(ACM MM'24) & 67.71 & 60.09 & 59.45 & 29.52 & 50.08 & 30.67 & 69.91 & 27.23 & 16.65 & 31.43 & 44.27 \\
            & MAMC~\cite{MAMC}~(ICLR'25) & 95.21 & 58.81 & 93.28 & 53.33 & 67.92 & 38.09 & 93.47 & 31.28 & 11.28 & 65.89 & 60.86 \\
            & ETF~\cite{ETF}~(ICML'25) & 76.14 & 59.53 & 64.33 & 31.52 & 51.80 & 33.30 & 80.55 & 31.56 & 25.92 & 55.57 & 51.02 \\
            & TMCEK~\cite{TMCEK}~(ICML'25) & 69.11 & 59.91 & 61.80 & 33.02 & 51.65 & 32.18 & 69.21 & 27.40 & 19.40 & 39.46 & 46.31 \\
            & FUML~\cite{FUML}~(ICML'25) & 75.79 & 89.88 & 92.10 & 63.74 & 69.05 & 36.66 & 92.75 & 37.96 & 24.34 & 64.87 & 64.71 \\
            & RML~\cite{RML}~(ICCV'25) & 75.29 & 76.81 & 77.05 & 55.43 & 60.45 & 35.09 & 83.31 & 31.17 & 24.08 & 63.45 & 58.21 \\
            & GTMC-HOA~\cite{GTMC-HOA}~(TMM'26) & 67.54 & 46.97 & 59.67 & 40.10 & 52.94 & 33.06 & 77.58 & 27.87 & 17.92 & 55.47 & 47.91 \\
            & TMLC~\cite{TMLC}~(AAAI'26) & 82.46 & 61.72 & 77.95 & 36.26 & 51.96 & 32.89 & 69.42 & 21.11 & 19.17 & 35.99 & 48.89 \\
            & BML~\cite{BML}~(CVPR'26) & \second{95.36} & \second{93.56} & \second{94.97} & \second{69.02} & \second{74.04} & \second{44.16} & \second{94.37} & \second{39.98} & \second{32.22} & \second{78.42} & \second{71.61} \\
            & \textbf{MRR (Ours)} & \best{95.82} & \best{95.13} & \best{95.60} & \best{72.22} & \best{75.01} & \best{46.87} & \best{95.05} & \best{43.31} & \best{33.40} & \best{79.75} & \best{73.21} \\
            \specialrule{1pt}{0pt}{0pt}
        \end{tabular}}
\end{table*}

\begin{figure*}[!t]
    \centering
    \includegraphics[width=1.0\linewidth]{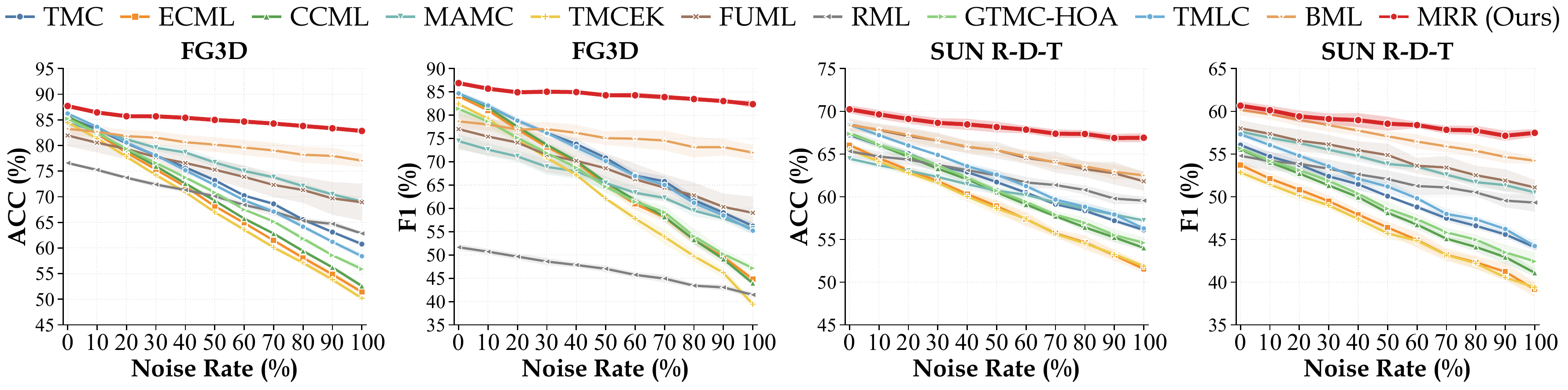}
    \caption{
        Performance comparison across 11 test-time view noisy correspondence rates (0\% to 100\%) on FG3D and
        SUN R-D-T.
    }
    \label{fig:nc-sun-fg3d}
\end{figure*}

\subsection{Protocols of View Noise}

Following~\Cref{definition3.1}, given a nominal noise rate $\eta$, we first sample $\eta N_{\mathcal{T}}$
instances without replacement. For each sampled instance, $\lfloor M/2\rfloor$ views are randomly marked as
noisy while the remaining are kept clean. We consider three noise settings:

\noindent \bluecircnum{1} \textbf{Test-time View Noisy Correspondence.}
For each view, we independently shuffle the marked observations among the sampled instances without changing
their target labels. Notably, a shuffled view is clean if its source and target labels agree, and noisy
otherwise.

\noindent \bluecircnum{2} \textbf{Test-time View Quality Degradation.}
For visual views, the marked observations are independently transformed following
ImageNet-C~\cite{hendrycks2019benchmarking}. The full visual pool covers noise, blur, and digital distortions.
For textual views, we use \texttt{Word Replacement}~\cite{QMF} and \texttt{Text Truncation}. Due to space
limits, the main paper reports seven operators (\texttt{Gaussian noise}, \texttt{impulse noise},
\texttt{defocus blur}, \texttt{motion blur}, \texttt{elastic}, \texttt{JPEG}, \texttt{Word Replacement}),
while the other operators and transformation details are all provided in the supplementary material.

\noindent \bluecircnum{3} \textbf{Hybrid Test-time View Noise.}
In this setting, we divide all marked views into two equal subsets. The first undergoes noisy correspondence,
while the second undergoes quality degradation, with the reported operators assigned in equal proportions.

\subsection{Main Results}

We compare MRR with 12 state-of-the-art multi-view learning methods. These methods include uncertainty- or
reliability-based approaches, namely TMC~\cite{TMC}, UIMC~\cite{UIMC}, ECML~\cite{ECML}, CCML~\cite{CCML},
ETF~\cite{ETF}, TMCEK~\cite{TMCEK}, FUML~\cite{FUML}, GTMC-HOA~\cite{GTMC-HOA}, TMLC~\cite{TMLC}, and
BML~\cite{BML}, as well as methods designed to improve representation quality (\eg, MAMC~\cite{MAMC}) or
robustness to cross-view misalignment (\eg, RML~\cite{RML}). We average results over ten random seeds for each
feature-vector dataset and over five for FG3D and SUN R-D-T.

\begin{table*}[t]
    \centering
    \caption{
        Test-time view quality degradation results (Noise: \texttt{Gaussian}, \texttt{Impulse}; Blur:
        \texttt{Defocus}, \texttt{Motion}; Digital: \texttt{Elastic}, \texttt{JPEG}) on FG3D at 50\% and 100\%
        noise rates.
    }
    \label{tab:fg3d-main-categories}
    \resizebox{1.0\textwidth}{!}{\renewcommand{\arraystretch}{1.0}
        \setlength{\tabcolsep}{3.5pt}
        \begin{tabular}{@{}c|l|cc|cc|cc|cc|cc|cc@{}}
            \specialrule{1.0pt}{0pt}{2.0pt}
            \multirow{3}{*}{\textbf{Noise}} & \multirow{3}{*}{\textbf{Method}} & \multicolumn{4}{c|}{\textbf{Noise}} & \multicolumn{4}{c|}{\textbf{Blur}} & \multicolumn{4}{c}{\textbf{Digital}} \\
            \cline{3-14}
            & & \multicolumn{2}{c|}{\textbf{Gaussian}} & \multicolumn{2}{c|}{\textbf{Impulse}} & \multicolumn{2}{c|}{\textbf{Defocus}} & \multicolumn{2}{c|}{\textbf{Motion}} & \multicolumn{2}{c|}{\textbf{Elastic}} & \multicolumn{2}{c}{\textbf{JPEG}} \\
            \cline{3-14}
            & & \textbf{Acc.} & \textbf{F1} & \textbf{Acc.} & \textbf{F1} & \textbf{Acc.} & \textbf{F1} & \textbf{Acc.} & \textbf{F1} & \textbf{Acc.} & \textbf{F1} & \textbf{Acc.} & \textbf{F1} \\
            \specialrule{0.5pt}{0.5pt}{0.5pt}
            \specialrule{0.5pt}{0.5pt}{0.5pt}
            \multirow{11}{*}{50\%} & TMC~\cite{TMC}~(ICLR'21) & 83.59 & 81.86 & 83.04 & 81.49 & 84.33 & \second{82.98} & 84.03 & \second{82.93} & 83.19 & 81.88 & 84.96 & 83.45 \\
            & ECML~\cite{ECML}~(AAAI'24) & 83.28 & 81.43 & 82.66 & 81.02 & 83.94 & 82.46 & 83.77 & 82.30 & 82.77 & 81.40 & 84.74 & 83.05 \\
            & CCML~\cite{CCML}~(ACM MM'24) & 83.58 & 81.71 & 83.49 & \second{82.18} & 83.92 & 82.81 & 83.52 & 81.91 & 83.57 & \second{82.30} & 84.91 & \second{83.63} \\
            & MAMC~\cite{MAMC}~(ICLR'25) & 80.13 & 69.12 & 78.29 & 67.75 & 80.17 & 69.37 & 79.55 & 68.83 & 79.35 & 69.15 & 83.49 & 73.18 \\
            & TMCEK~\cite{TMCEK}~(ICML'25) & 82.19 & 78.78 & 80.74 & 78.39 & 82.38 & 79.97 & 82.26 & 79.66 & 82.10 & 79.35 & 83.68 & 81.07 \\
            & FUML~\cite{FUML}~(ICML'25) & 78.26 & 72.06 & 75.74 & 69.97 & 78.66 & 72.98 & 77.94 & 71.97 & 77.63 & 71.76 & 80.83 & 75.59 \\
            & RML~\cite{RML}~(ICCV'25) & 75.48 & 50.83 & 75.34 & 50.82 & 75.60 & 51.04 & 75.61 & 51.02 & 74.14 & 50.06 & 76.18 & 51.39 \\
            & GTMC-HOA~\cite{GTMC-HOA}~(TMM'26) & 83.33 & 79.23 & 83.29 & 79.09 & 83.63 & 79.35 & 83.39 & 79.20 & 83.29 & 79.32 & 84.68 & 80.69 \\
            & TMLC~\cite{TMLC}~(AAAI'26) & \second{84.79} & \second{82.21} & \second{84.35} & 81.47 & \second{85.10} & 82.90 & \second{84.98} & 82.80 & \second{84.05} & 81.91 & \second{85.45} & 83.39 \\
            & BML~\cite{BML}~(CVPR'26) & 81.26 & 76.58 & 80.89 & 76.02 & 81.09 & 76.46 & 80.74 & 75.87 & 81.22 & 76.44 & 82.54 & 77.85 \\
            & \textbf{MRR (Ours)} & \best{86.20} & \best{85.46} & \best{86.10} & \best{85.36} & \best{86.03} & \best{85.44} & \best{85.89} & \best{85.23} & \best{85.99} & \best{85.26} & \best{87.14} & \best{86.21} \\
            \specialrule{0.5pt}{0.5pt}{0.5pt}
            \multirow{11}{*}{100\%} & TMC~\cite{TMC}~(ICLR'21) & 81.86 & 79.53 & 80.57 & 78.45 & 83.14 & 81.48 & 82.57 & 81.29 & 81.09 & \second{79.98} & 84.46 & 82.73 \\
            & ECML~\cite{ECML}~(AAAI'24) & 81.35 & 79.22 & 80.09 & 78.10 & 82.81 & 80.79 & 82.49 & 80.37 & 80.33 & 78.88 & 84.10 & 82.14 \\
            & CCML~\cite{CCML}~(ACM MM'24) & 81.63 & 78.61 & 81.31 & \second{79.51} & 82.19 & 80.67 & 81.70 & 79.98 & 81.35 & 79.96 & 84.28 & 82.45 \\
            & MAMC~\cite{MAMC}~(ICLR'25) & 76.26 & 63.73 & 72.42 & 59.78 & 76.42 & 64.75 & 75.31 & 63.26 & 74.42 & 63.34 & 82.60 & 72.11 \\
            & TMCEK~\cite{TMCEK}~(ICML'25) & 79.92 & 76.07 & 77.11 & 75.06 & 80.40 & 77.87 & 80.18 & 77.56 & 79.67 & 76.95 & 83.22 & 80.45 \\
            & FUML~\cite{FUML}~(ICML'25) & 74.79 & 66.95 & 69.73 & 60.72 & 75.78 & 68.51 & 74.28 & 66.70 & 73.25 & 65.69 & 79.57 & 73.31 \\
            & RML~\cite{RML}~(ICCV'25) & 74.62 & 50.29 & 74.41 & 50.24 & 74.94 & 50.64 & 74.75 & 50.47 & 72.17 & 48.71 & 76.11 & 51.32 \\
            & GTMC-HOA~\cite{GTMC-HOA}~(TMM'26) & 81.44 & 76.63 & 81.22 & 76.72 & 82.15 & 77.34 & 81.76 & 77.14 & 81.46 & 76.89 & 84.32 & 79.89 \\
            & TMLC~\cite{TMLC}~(AAAI'26) & \second{83.52} & \second{80.50} & \second{82.46} & \second{79.51} & \second{84.13} & \second{81.77} & \second{83.88} & \second{81.60} & \second{81.90} & 79.93 & \second{84.87} & \second{82.91} \\
            & BML~\cite{BML}~(CVPR'26) & 79.20 & 74.08 & 78.57 & 73.69 & 79.17 & 74.21 & 78.54 & 73.08 & 79.24 & 74.42 & 81.95 & 77.00 \\
            & \textbf{MRR (Ours)} & \best{84.97} & \best{83.81} & \best{84.43} & \best{83.34} & \best{84.86} & \best{84.08} & \best{84.57} & \best{83.68} & \best{84.64} & \best{84.18} & \best{86.80} & \best{85.65} \\
            \specialrule{1pt}{0pt}{0pt}
        \end{tabular}}
\end{table*}

\begin{figure*}[!t]
    \centering
    \includegraphics[width=1.0\linewidth]{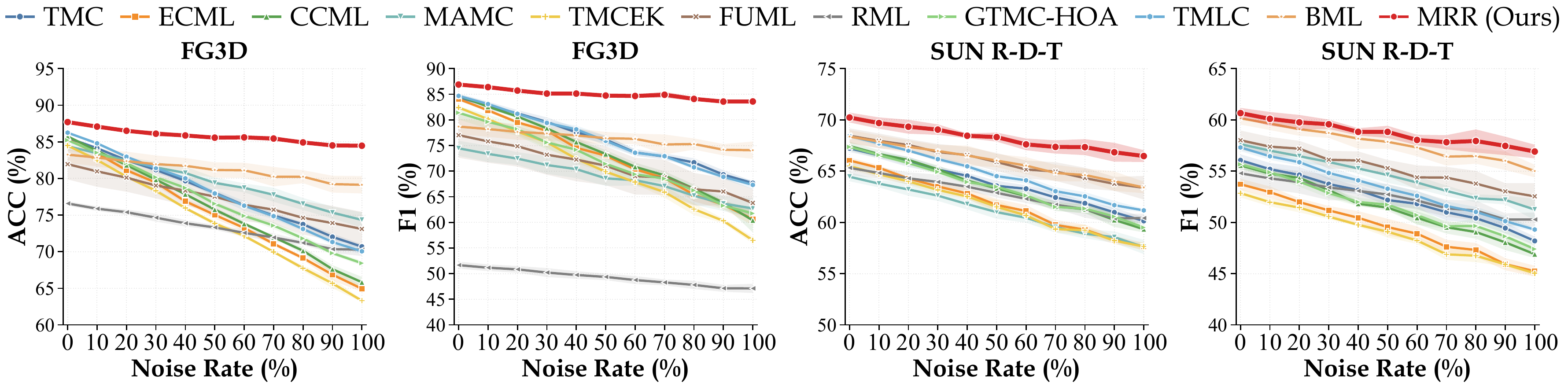}
    \caption{
        Performance comparison under different hybrid test-time view noise rates on FG3D and SUN R-D-T
        datasets.
    }
    \label{hybrid-performance}
\end{figure*}

\subsubsection{Results on Test-time View Noisy Correspondence}
\Cref{tab:multi-view-tnc} shows a clear noise-dependent advantage for MRR. On the ten feature-vector datasets,
its average accuracy is $81.17\%$, $76.96\%$, and $73.21\%$ at $0\%$, $50\%$, and $100\%$ noise, compared with
$81.12\%$, $76.37\%$, and $71.61\%$ for BML. The difference is almost negligible on clean inputs, but grows to
$1.60$ points when every sample is exposed to the nominal corruption. At this highest noise level, MRR ranks
first on all ten datasets, with particularly clear gains over BML on LandUse ($+3.20$ points), CCV ($+2.71$
points), and NUS ($+3.33$ points). \Cref{fig:nc-sun-fg3d} exhibits the same tendency on FG3D and SUN R-D-T,
where the advantage becomes more visible as the noise rate increases. These results reflect a distinction that
is central to MRR, \ie, a mismatched view can be highly confident about its own source content while remaining
irrelevant to the target instance. By learning task consistency from revealed targets and modeling each view
in the context of the complete sample, MRR can preserve useful evidence while reducing the influence of
misleading predictions.

\subsubsection{Results on Test-time View Quality Degradation}
\Cref{tab:fg3d-main-categories} and~\Cref{tab:sun-mixed-replace-main} ask whether the reliability learned from
correspondence perturbations remains useful when the correspondence is correct but the view content is
degraded. MRR gives the best accuracy and Macro-F1 for all six operators at both noise rates on FG3D and SUN
R-D-T. For instance, under $100\%$ \texttt{impulse} degradation on FG3D, it reaches $84.43\%$ accuracy and
$83.34\%$ Macro-F1, compared with $82.46\%$ and $79.51\%$ for the strongest competing baseline and $78.57\%$
and $73.69\%$ for BML. A similar advantage appears on SUN R-D-T under \texttt{elastic} degradation with
\texttt{word replacement}, where MRR improves over BML in both metrics. These results support our central
finding that task-consistency supervision revealed by noisy correspondence remains useful across different
corruption mechanisms. The gains across the evaluated visual and textual degradations demonstrate this
transfer without degradation-specific reliability training and align with the explanation in
Sec.~\ref{sec:reliability-ranking-transfer} of how reliability rankings transfer in the
probability-discrepancy space.

\begin{table*}[t]
    \centering
    \caption{
        Test-time view quality degradation results on SUN R-D-T at 50\% and 100\% noise rates. Visual
        degradation follows Table~\ref{tab:fg3d-main-categories}, while textual views
        additionally use \texttt{Word Replacement}.
    }
    \label{tab:sun-mixed-replace-main}
    \resizebox{1.0\textwidth}{!}{\renewcommand{\arraystretch}{1.0}
        \setlength{\tabcolsep}{3.5pt}
        \begin{tabular}{@{}c|l|cc|cc|cc|cc|cc|cc@{}}
            \specialrule{1.0pt}{0pt}{2.0pt}
            \multirow{3}{*}{\textbf{Noise}} & \multirow{3}{*}{\textbf{Method}} & \multicolumn{4}{c|}{\textbf{Noise}} & \multicolumn{4}{c|}{\textbf{Blur}} & \multicolumn{4}{c}{\textbf{Digital}} \\
            \cline{3-14}
            & & \multicolumn{2}{c|}{\textbf{Gaussian}} & \multicolumn{2}{c|}{\textbf{Impulse}} & \multicolumn{2}{c|}{\textbf{Defocus}} & \multicolumn{2}{c|}{\textbf{Motion}} & \multicolumn{2}{c|}{\textbf{Elastic}} & \multicolumn{2}{c}{\textbf{JPEG}} \\
            \cline{3-14}
            & & \textbf{Acc.} & \textbf{F1} & \textbf{Acc.} & \textbf{F1} & \textbf{Acc.} & \textbf{F1} & \textbf{Acc.} & \textbf{F1} & \textbf{Acc.} & \textbf{F1} & \textbf{Acc.} & \textbf{F1} \\
            \specialrule{0.5pt}{0.5pt}{0.5pt}
            \specialrule{0.5pt}{0.5pt}{0.5pt}
            \multirow{11}{*}{50\%} & TMC~\cite{TMC}~(ICLR'21) & 66.04 & 54.83 & 66.03 & 54.79 & 65.69 & 54.45 & 65.65 & 54.32 & 66.30 & 55.11 & 66.28 & 55.16 \\
            & ECML~\cite{ECML}~(AAAI'24) & 64.59 & 52.34 & 64.58 & 52.33 & 64.51 & 52.15 & 64.42 & 52.09 & 64.85 & 52.62 & 64.86 & 52.61 \\
            & CCML~\cite{CCML}~(ACM MM'24) & 66.16 & 54.38 & 66.33 & 54.57 & 65.97 & 54.07 & 66.06 & 54.15 & 66.47 & 54.54 & 66.42 & 54.51 \\
            & MAMC~\cite{MAMC}~(ICLR'25) & 61.40 & 55.03 & 61.39 & 54.99 & 61.48 & 54.93 & 61.40 & 54.86 & 62.07 & 55.67 & 62.18 & 55.52 \\
            & TMCEK~\cite{TMCEK}~(ICML'25) & 64.15 & 51.52 & 64.19 & 51.55 & 63.95 & 51.23 & 63.95 & 51.19 & 64.38 & 51.71 & 64.48 & 51.82 \\
            & FUML~\cite{FUML}~(ICML'25) & 66.49 & 56.07 & 66.60 & 56.11 & 66.67 & 56.02 & 66.59 & 55.96 & 67.23 & 56.72 & 67.16 & 56.74 \\
            & RML~\cite{RML}~(ICCV'25) & 63.14 & 53.03 & 63.10 & 52.97 & 63.23 & 53.11 & 63.13 & 53.00 & 63.82 & 53.60 & 63.96 & 53.76 \\
            & GTMC-HOA~\cite{GTMC-HOA}~(TMM'26) & 65.86 & 54.27 & 65.82 & 54.19 & 65.77 & 54.13 & 65.74 & 54.08 & 66.11 & 54.54 & 66.14 & 54.53 \\
            & TMLC~\cite{TMLC}~(AAAI'26) & \second{67.09} & 56.06 & \second{67.07} & 56.01 & \second{66.84} & 55.77 & 66.78 & 55.68 & \second{67.47} & 56.43 & \second{67.42} & 56.36 \\
            & BML~\cite{BML}~(CVPR'26) & 66.52 & \second{58.17} & 66.49 & \second{58.15} & 66.83 & \second{58.44} & \second{66.86} & \second{58.42} & 67.10 & \second{58.94} & 67.05 & \second{58.71} \\
            & \textbf{MRR (Ours)} & \best{68.36} & \best{58.77} & \best{68.49} & \best{58.97} & \best{68.87} & \best{59.04} & \best{68.78} & \best{58.95} & \best{69.51} & \best{59.96} & \best{69.41} & \best{59.71} \\
            \specialrule{0.5pt}{0.5pt}{0.5pt}
            \multirow{11}{*}{100\%} & TMC~\cite{TMC}~(ICLR'21) & 65.00 & 53.68 & 64.98 & 53.70 & 64.61 & 53.18 & 64.39 & 52.92 & 65.37 & 54.07 & 65.55 & 54.36 \\
            & ECML~\cite{ECML}~(AAAI'24) & 63.54 & 51.46 & 63.41 & 51.25 & 63.29 & 51.04 & 63.21 & 50.98 & 64.01 & 51.83 & 63.98 & 51.74 \\
            & CCML~\cite{CCML}~(ACM MM'24) & 64.82 & 53.05 & 65.08 & 53.22 & 64.45 & 52.42 & 64.73 & 52.68 & 65.63 & 53.78 & 65.64 & 53.74 \\
            & MAMC~\cite{MAMC}~(ICLR'25) & 58.27 & 52.40 & 58.39 & 52.48 & 58.65 & 52.44 & 58.57 & 52.48 & 59.28 & 53.31 & 59.97 & 53.20 \\
            & TMCEK~\cite{TMCEK}~(ICML'25) & 63.09 & 50.55 & 63.08 & 50.52 & 62.84 & 50.10 & 62.84 & 50.18 & 63.58 & 50.80 & 63.67 & 50.90 \\
            & FUML~\cite{FUML}~(ICML'25) & 64.68 & 54.08 & 64.62 & 53.91 & 64.66 & 53.44 & 64.70 & 53.52 & 65.78 & 55.02 & 65.97 & 55.39 \\
            & RML~\cite{RML}~(ICCV'25) & 61.36 & 51.62 & 61.22 & 51.51 & 61.41 & 51.60 & 61.38 & 51.62 & 62.47 & 52.40 & 62.66 & 52.48 \\
            & GTMC-HOA~\cite{GTMC-HOA}~(TMM'26) & 64.20 & 52.65 & 64.31 & 52.66 & 64.11 & 52.34 & 64.11 & 52.31 & 64.90 & 53.38 & 65.05 & 53.42 \\
            & TMLC~\cite{TMLC}~(AAAI'26) & \second{66.14} & 54.98 & \second{66.11} & 54.99 & \second{65.58} & 54.31 & \second{65.45} & 54.22 & \second{66.69} & 55.55 & \second{66.46} & 55.24 \\
            & BML~\cite{BML}~(CVPR'26) & 64.24 & \second{55.97} & 64.45 & \second{56.23} & 65.24 & \second{56.74} & 65.18 & \second{56.67} & 65.66 & \second{57.55} & 65.78 & \second{57.39} \\
            & \textbf{MRR (Ours)} & \best{66.26} & \best{57.06} & \best{66.34} & \best{57.23} & \best{67.03} & \best{57.10} & \best{66.92} & \best{57.09} & \best{68.45} & \best{58.84} & \best{68.21} & \best{58.39} \\
            \specialrule{1pt}{0pt}{0pt}
        \end{tabular}}
\end{table*}

\begin{table}[t]
    \centering
    \caption{Ablation results under test-time view noisy correspondence on the feature-vector datasets, SUN
        R-D-T, and FG3D. Results are averaged over eleven noise rates from 0\% to 100\% and across seeds;
        feature-vector results are additionally averaged over ten datasets.}
    \label{tab:loss_ablation_nc}
    \resizebox{\linewidth}{!}{\renewcommand{\arraystretch}{1.0}
        \setlength{\tabcolsep}{4pt}
        \begin{tabular}{@{}c|ccc|c|cc|cc@{}}
            \specialrule{1.0pt}{0pt}{2.0pt}
            \multirow{2}{*}{\textbf{No.}} & \multicolumn{3}{c|}{\textbf{Loss Functions}} & \textbf{Feature} & \multicolumn{2}{c|}{\textbf{SUN R-D-T}} & \multicolumn{2}{c}{\textbf{FG3D}} \\
            \cline{2-9}
            & $\mathcal{L}_{dist}$ & $\mathcal{L}_{count}$ & $\mathcal{L}_{\alpha}$ & \textbf{Acc.} & \textbf{Acc.} & \textbf{F1} & \textbf{Acc.} & \textbf{F1} \\
            \specialrule{0.5pt}{0.5pt}{0.5pt}
            \#1 & \checkmark & & & 73.26 & 65.94 & 55.67 & 81.15 & 80.20 \\
            \#2 & & \checkmark & & 69.77 & 65.04 & 54.81 & 79.19 & 76.97 \\
            \#3 & & & \checkmark & 69.64 & 64.25 & 53.95 & 79.99 & 77.84 \\
            \#4 & \checkmark & \checkmark & & \second{76.76} & \second{67.50} & \second{57.71} & \second{84.66} & \second{84.38} \\
            \#5 & \checkmark & & \checkmark & 73.36 & 65.99 & 55.81 & 81.99 & 80.92 \\
            \#6 & & \checkmark & \checkmark & 69.78 & 64.85 & 54.72 & 79.81 & 77.62 \\
            \specialrule{0.5pt}{0.5pt}{0.5pt}
            \#7 & \checkmark & \checkmark & \checkmark & \best{77.02} & \best{68.24} & \best{58.68} & \best{84.99} & \best{84.44} \\
            \specialrule{1pt}{0pt}{0pt}
        \end{tabular}}
\end{table}

\subsubsection{Results on Hybrid Test-time View Noise}
\Cref{hybrid-performance} considers the more realistic case in which correspondence mismatch and content
degradation occur together. MRR stays above the competing methods on both datasets and for both metrics across
the plotted noise levels, while its performance decreases more gradually as the mixture becomes more severe.
This behavior is consistent with the complementary roles of its two components. The contextual reliability
estimator can recognize evidence that is semantically unrelated to the target, whereas hesitation-aware fusion
prevents an uncertain reliability estimate from dominating the prediction. Such a balance is useful when a
mismatched view looks visually plausible or when a degraded view still contains partial but valuable class
information. The hybrid results therefore suggest that MRR provides a unified task-oriented reliability
mechanism without needing to know the corruption type at inference time.

\subsection{Ablation Studies}

We examine the contributions of distribution supervision ($\mathcal{L}_{\mathrm{dist}}$), count supervision
($\mathcal{L}_{\mathrm{count}}$), and fusion calibration ($\mathcal{L}_{\alpha}$) by comparing seven
combinations, while retaining the classification loss in every variant. \Cref{tab:loss_ablation_nc}
and~\Cref{tab:loss_ablation_combined_fg3d_sun} report results under noisy correspondence and quality
degradation, respectively, with configuration \#7 corresponding to the complete MRR model. These comparisons
assess both how reliability is learned and how it is used during fusion.

\begin{table*}[t]
    \centering
    \caption{Ablation results under test-time view quality degradation on FG3D and SUN R-D-T, covering
        \texttt{Gaussian}, \texttt{Defocus}, and \texttt{Elastic}. Textual views in SUN R-D-T use \texttt{Word
        Replacement}. Results are averaged over eleven noise rates from 0\% to 100\% and across seeds.}
    \label{tab:loss_ablation_combined_fg3d_sun}
    \resizebox{0.88\linewidth}{!}{\renewcommand{\arraystretch}{1.0}
        \setlength{\tabcolsep}{3.5pt}
        \begin{tabular}{@{}c|ccc|cc|cc|cc|cc|cc|cc@{}}
            \specialrule{1.0pt}{0pt}{2.0pt}
            \multirow{2}{*}{\textbf{No.}} & \multicolumn{3}{c|}{\textbf{Loss Functions}} & \multicolumn{6}{c|}{\textbf{FG3D}} & \multicolumn{6}{c}{\textbf{SUN R-D-T (+\texttt{Word Replacement})}} \\
            \cline{2-16}
            & \multirow{2}{*}{$\mathcal{L}_{dist}$} & \multirow{2}{*}{$\mathcal{L}_{count}$} & \multirow{2}{*}{$\mathcal{L}_{\alpha}$} & \multicolumn{2}{c|}{\textbf{Gaussian}} & \multicolumn{2}{c|}{\textbf{Defocus}} & \multicolumn{2}{c|}{\textbf{Elastic}} & \multicolumn{2}{c|}{\textbf{Gaussian}} & \multicolumn{2}{c|}{\textbf{Defocus}} & \multicolumn{2}{c}{\textbf{Elastic}} \\
            \cline{5-16}
            & & & & \textbf{Acc.} & \textbf{F1} & \textbf{Acc.} & \textbf{F1} & \textbf{Acc.} & \textbf{F1} & \textbf{Acc.} & \textbf{F1} & \textbf{Acc.} & \textbf{F1} & \textbf{Acc.} & \textbf{F1} \\
            \specialrule{0.5pt}{0.5pt}{0.5pt}
            \#1 & \checkmark & & & 83.89 & 82.84 & 83.89 & 82.81 & 83.50 & 82.50 & 65.75 & 55.68 & 66.00 & 55.73 & 66.46 & 56.35 \\
            \#2 & & \checkmark & & 84.81 & 83.27 & 84.82 & 83.29 & 84.67 & 83.25 & \second{67.49} & 57.22 & \second{67.51} & 57.20 & \second{68.09} & 57.87 \\
            \#3 & & & \checkmark & 85.04 & 83.40 & 85.05 & 83.55 & 85.12 & 83.67 & 66.29 & 55.97 & 66.57 & 56.24 & 67.13 & 57.04 \\
            \#4 & \checkmark & \checkmark & & \second{85.66} & \second{85.09} & \second{85.54} & \second{85.09} & \second{85.30} & \second{84.92} & 67.09 & \second{57.49} & 67.45 & \second{57.70} & 67.71 & \second{58.04} \\
            \#5 & \checkmark & & \checkmark & 84.75 & 83.56 & 84.67 & 83.52 & 84.52 & 83.55 & 66.49 & 56.40 & 66.68 & 56.45 & 67.51 & 57.41 \\
            \#6 & & \checkmark & \checkmark & 85.01 & 83.36 & 85.01 & 83.43 & 85.02 & 83.56 & 67.10 & 57.00 & 67.34 & 57.27 & 67.85 & 57.89 \\
            \specialrule{0.5pt}{0.5pt}{0.5pt}
            \#7 & \checkmark & \checkmark & \checkmark & \best{86.21} & \best{85.32} & \best{86.20} & \best{85.45} & \best{86.14} & \best{85.42} & \best{68.39} & \best{58.93} & \best{68.68} & \best{58.94} & \best{69.39} & \best{59.82} \\
            \specialrule{1pt}{0pt}{0pt}
        \end{tabular}}
\end{table*}

\begin{figure}[!t]
    \centering
    \begin{minipage}[b]{0.49\linewidth}
        \centering
        \includegraphics[width=\linewidth]{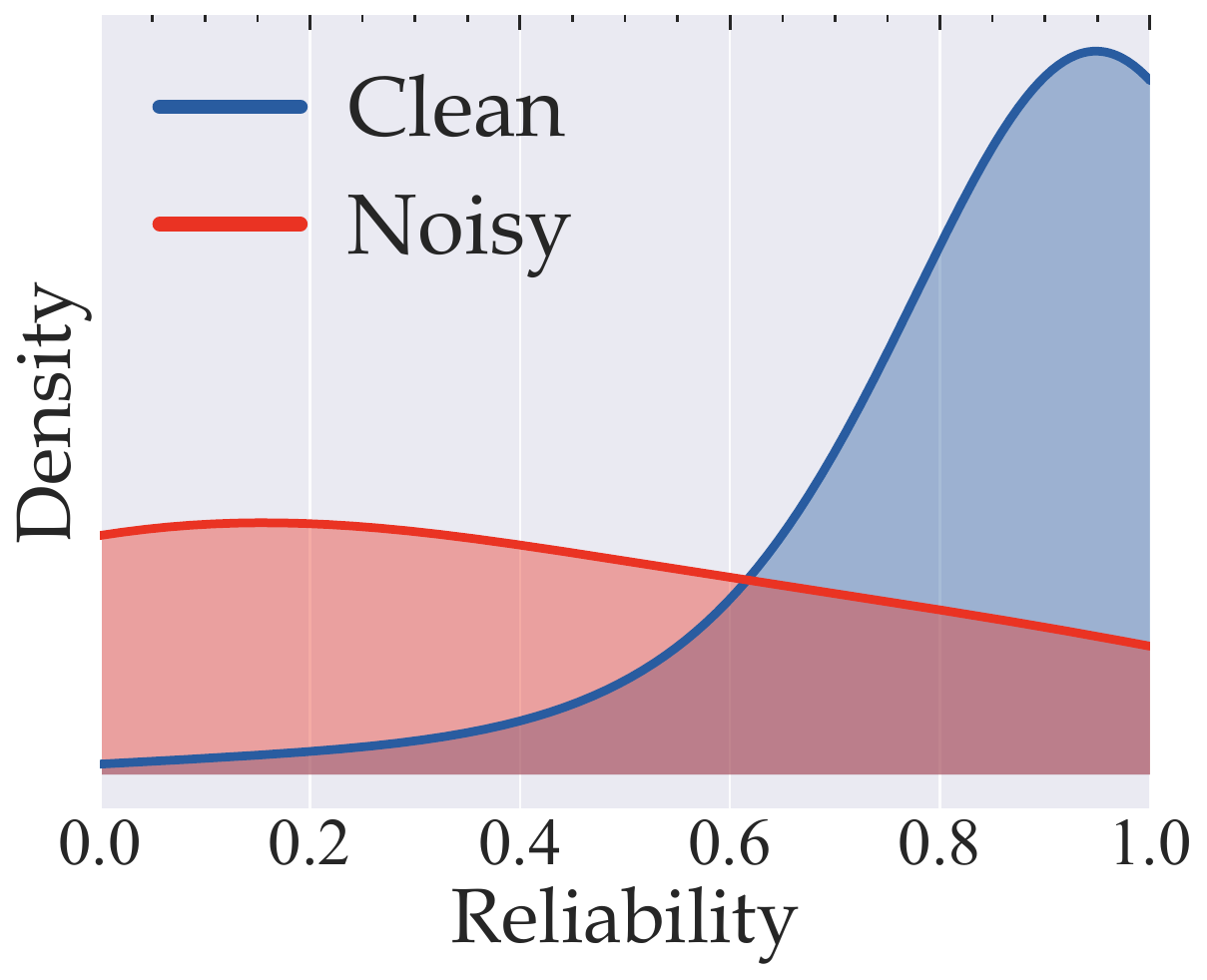}
        \panelcaption{(a) FG3D}
    \end{minipage}\hfill
    \begin{minipage}[b]{0.49\linewidth}
        \centering
        \includegraphics[width=\linewidth]{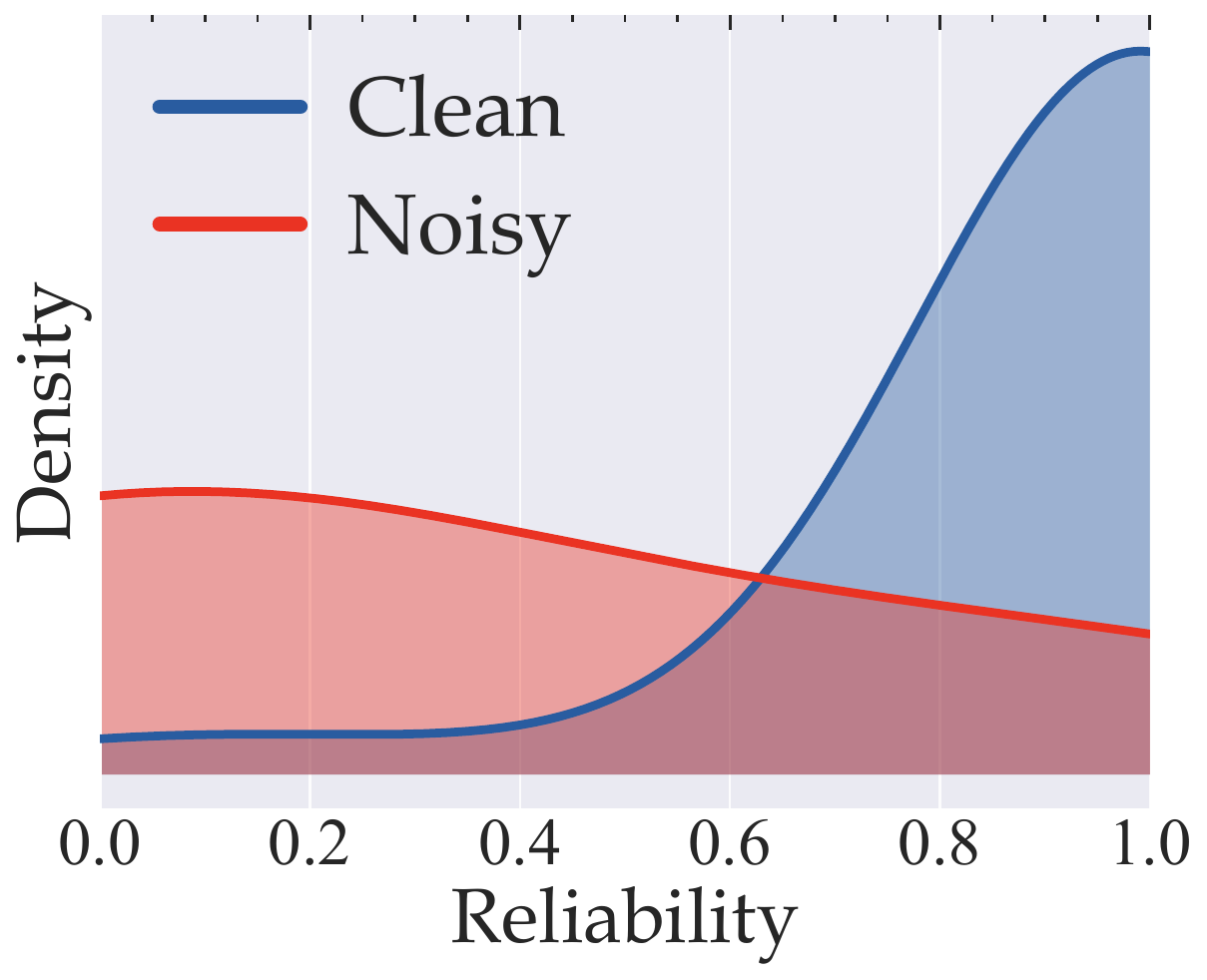}
        \panelcaption{(b) SUN R-D-T}
    \end{minipage}\par\smallskip
    \begin{minipage}[b]{0.49\linewidth}
        \centering
        \includegraphics[width=\linewidth]{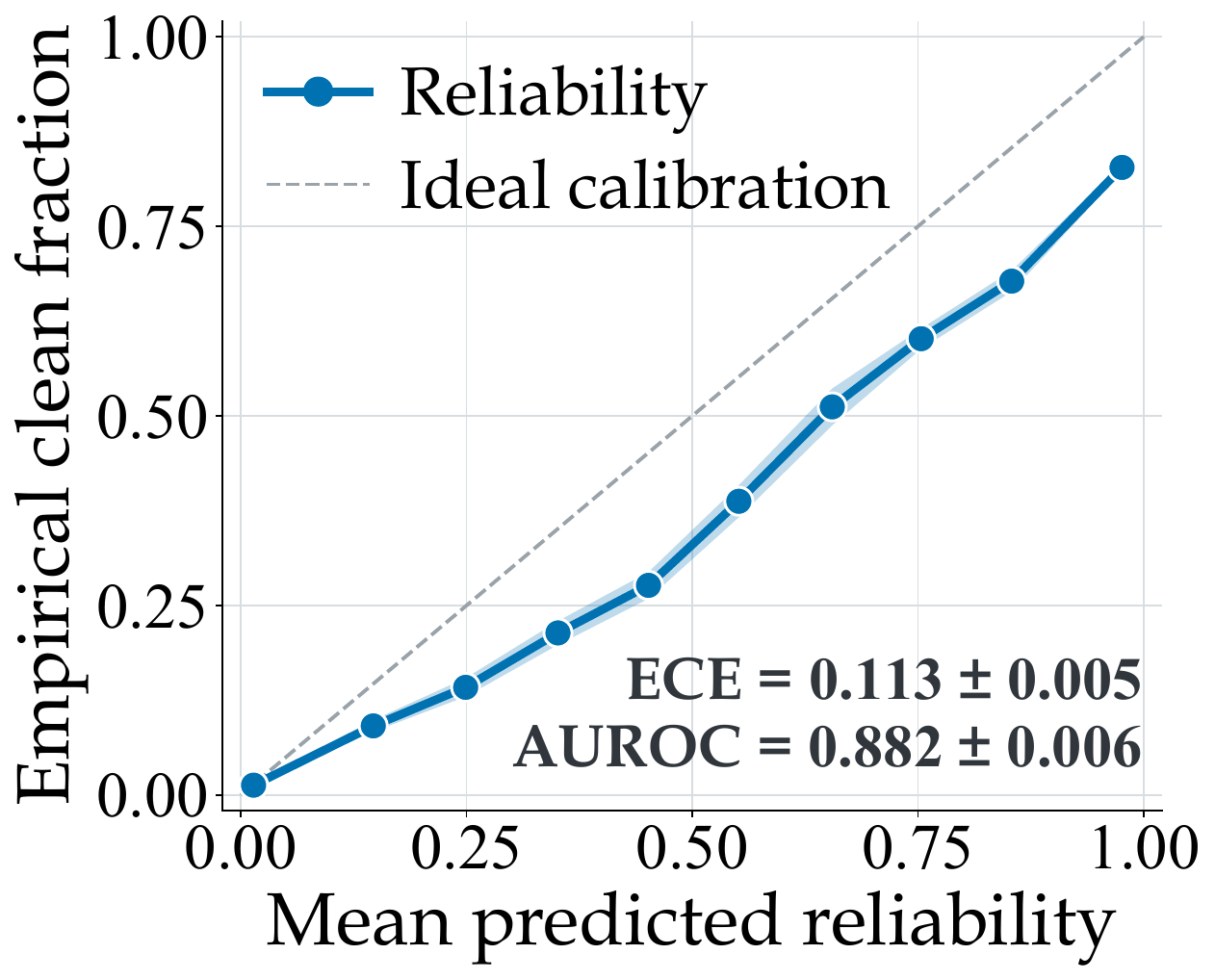}
        \panelcaption{(c) FG3D}
    \end{minipage}\hfill
    \begin{minipage}[b]{0.49\linewidth}
        \centering
        \includegraphics[width=\linewidth]{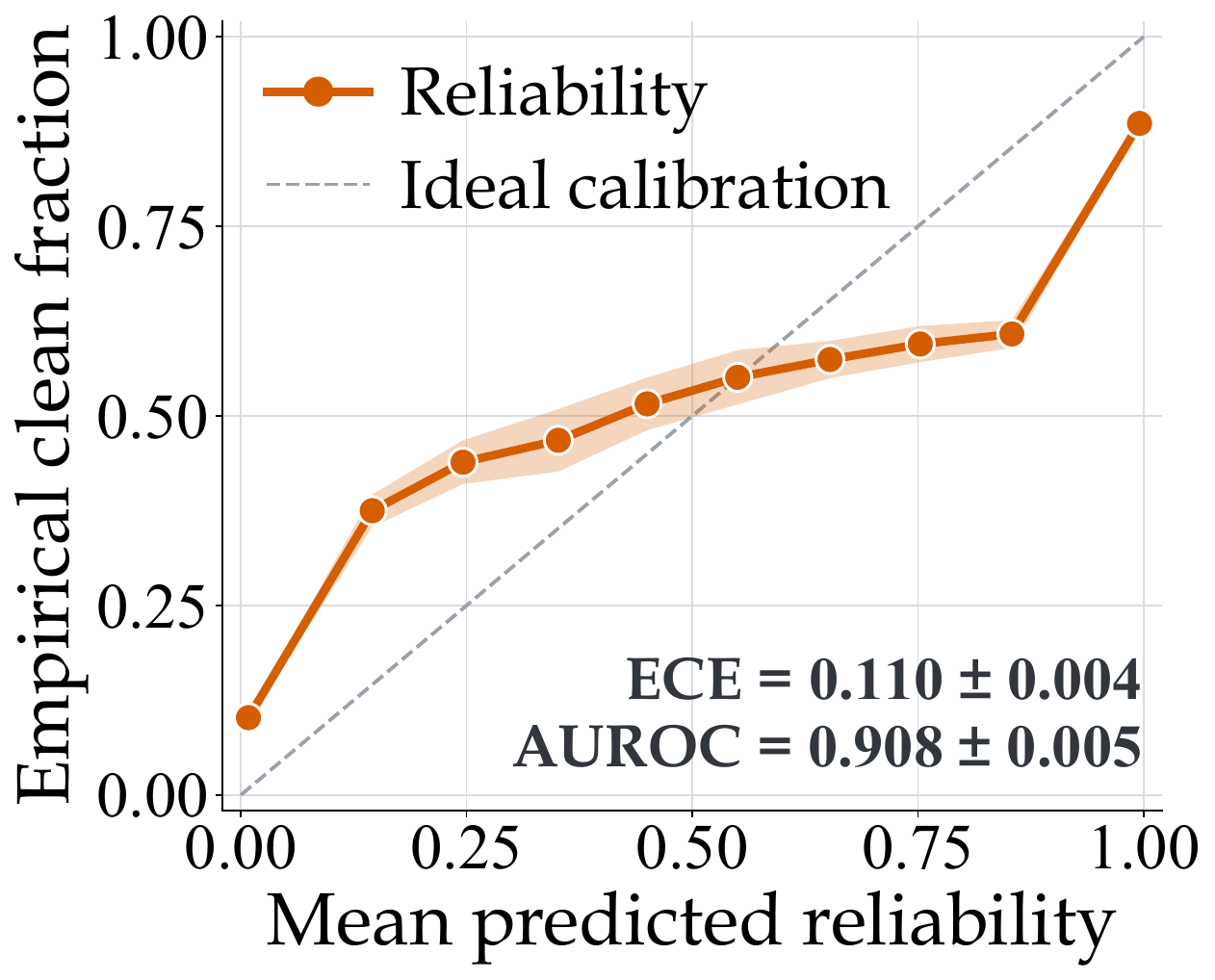}
        \panelcaption{(d) SUN R-D-T}
    \end{minipage}\par
    \caption{Reliability visualization on FG3D and SUN R-D-T. The top row (a,b) shows the density
        distributions of predicted reliability for clean and noisy views, while the bottom row (c,d) compares
        the mean predicted reliability with the empirical fraction of clean views, and the dashed diagonal
        denotes ideal calibration. ECE and AUROC are reported as mean $\pm$ std across seeds.}
    \label{visualization}
\end{figure}

\begin{figure*}[!t]
    \centering
    \includegraphics[width=1.0\linewidth]{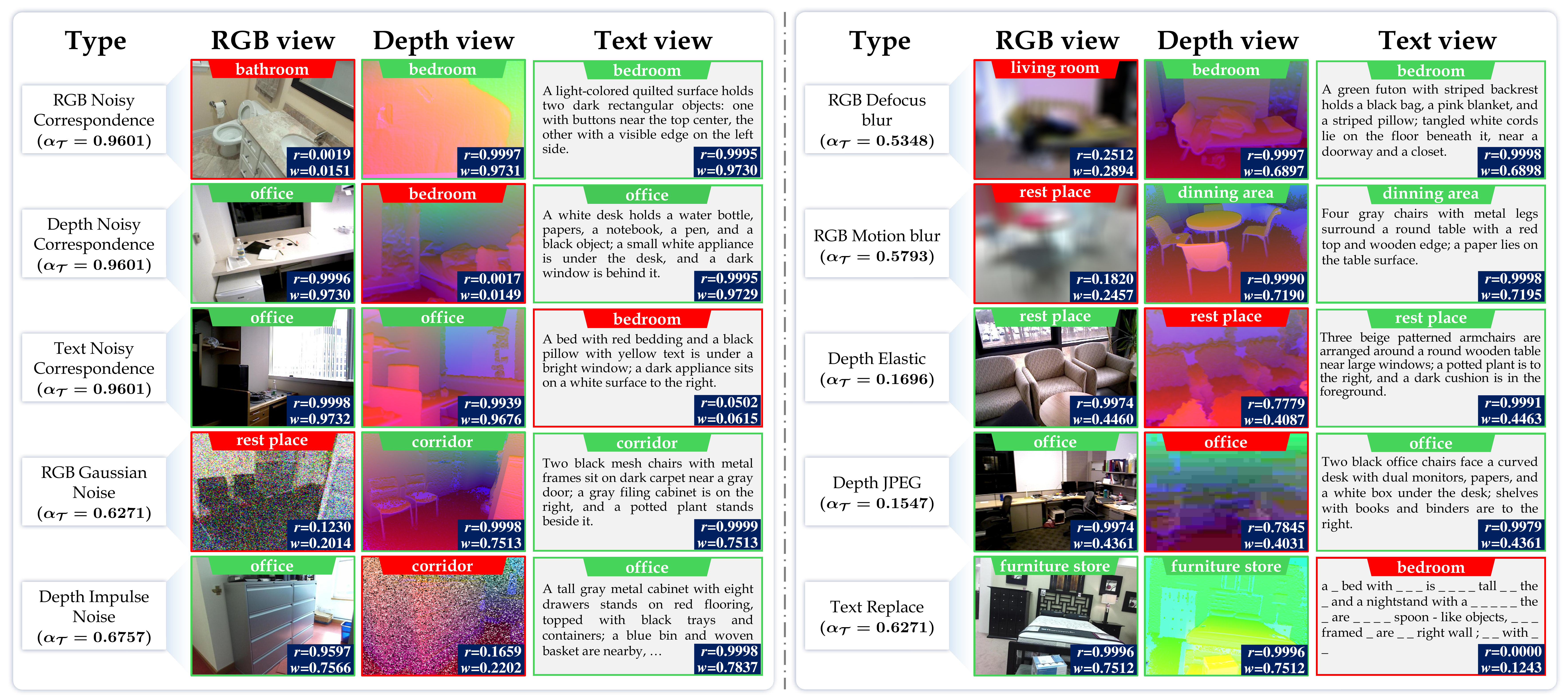}
    \caption{Qualitative case study on SUN R-D-T under test-time view noise. Each row lists the noise type and
        scenario-level fusion coefficient. For each RGB, depth, or text view, the label at the top gives the
        predicted class, and the lower-right corner shows the reliability score $r$ and final fusion weight
        $w$. Red and green borders indicate corrupted and clean views, respectively.}
    \label{case_study}
\end{figure*}

The two reliability losses are particularly effective when used together. In~\Cref{tab:loss_ablation_nc},
combining them (\#4) raises feature-vector accuracy to $76.76\%$, compared with $73.26\%$ using distribution
supervision alone (\#1) and $69.77\%$ using count supervision alone (\#2). On FG3D, Macro-F1 similarly
increases to $84.38\%$ from $80.20\%$ and $76.97\%$. This pattern agrees with their complementary roles
in~\Cref{sec:reliability-estimation}, \ie, distribution supervision determines where reliability should be
allocated, while count supervision constrains its total mass. \Cref{tab:loss_ablation_combined_fg3d_sun} also
shows higher FG3D accuracy and Macro-F1 for \#4 than for either loss alone across all three degradations,
suggesting that controlling both aspects benefits transfer beyond correspondence noise.

Fusion calibration provides further gains once both reliability losses are present. Comparing \#4 with \#7
in~\Cref{tab:loss_ablation_nc}, SUN R-D-T accuracy improves from $67.50\%$ to $68.24\%$, and Macro-F1 from
$57.71\%$ to $58.68\%$. Across its three degradation settings in~\Cref{tab:loss_ablation_combined_fg3d_sun},
the corresponding gains are $1.23$--$1.68$ and $1.24$--$1.78$ points. However, adding $\mathcal{L}_{\alpha}$
to a single reliability loss does not consistently improve performance (\#1 versus \#5 and \#2 versus \#6).
This suggests that adapting fusion strength cannot reliably compensate for incomplete reliability supervision.
With both losses in place, hesitation-aware fusion can better balance selective weighting and uniform
aggregation, and the complete model achieves the highest mean performance in every reported column of both
tables.

\subsection{Reliability Visualization}
\label{sec:reliability-visualization}

\Cref{visualization} examines whether the learned reliability scores distinguish protocol-defined clean and
noisy views and how closely the scores track the observed fraction of clean views. The upper panels show a
clear separation between clean and noisy views, \ie, clean views concentrate toward high reliability, whereas
noisy views receive substantially lower scores, with the separation remaining visible for both FG3D and SUN
R-D-T. The lower panels provide a complementary calibration view by grouping predictions according to their
mean reliability. In both datasets, the empirical clean fraction increases with the predicted score and
follows the ideal diagonal reasonably closely, and the resulting ECE values are $0.113\pm0.005$ for FG3D and
$0.110\pm0.004$ for SUN R-D-T, while AUROC reaches $0.882\pm0.006$ and $0.908\pm0.005$, respectively. For the
within-instance comparison in Sec.~\ref{sec:reliability-ranking-transfer}, we select clean--degraded pairs in
which the clean view assigns more probability to the true class. The clean view receives the higher
reliability score on $66.02\%$ of these pairs on FG3D and $78.20\%$ on SUN R-D-T, averaged across degradation
conditions and five seeds on the full test sets. For pairs with a true-class probability gap of at least
$0.10$, the corresponding rates increase to $70.90\%$ and $83.72\%$, respectively, and on pairs where the
clean view predicts the true class while the degraded view misclassifies, they reach $83.10\%$ on FG3D and
$87.92\%$ on SUN R-D-T. Sec.~\ref{sec:supp-ranking-evaluation} of the supplementary material details the evaluation protocol.

\subsection{Case Study}

\Cref{case_study} illustrates how MRR assigns reliability and fusion weights in individual SUN R-D-T samples.
Under noisy correspondence, the mismatched view receives very low reliability and is almost removed from the
fusion, while the clean views retain most of the contribution. Under obvious visual or textual corruption,
reliability plays the same view-level role by identifying which prediction is less consistent with the target.
The fusion weight, however, also depends on the scenario-level uncertainty, \ie, when a degraded view remains
partially informative, MRR reduces its contribution without discarding it completely, whereas clearly unusable
views are suppressed more strongly. Thus, reliability determines which views should be trusted, while adaptive
fusion controls how decisively that trust should affect the final prediction.

\section{Conclusion}

In this paper, we proposed Mismatch Reveals Reliability (MRR) for robust multi-view learning under test-time
view noise. MRR reveals task-consistency supervision through controlled mismatches and adapts its influence on
fusion. Our analysis and experiments across three benchmark types support transfer to diverse quality
degradations without enumerating them during reliability training. Our evaluation nevertheless assumes that
all views are available and some remain clean. Extending MRR to missing views and recognizing insufficient
reliable evidence when most or all views are corrupted are promising directions for future work.

\IEEEtriggeratref{50}

\onecolumn
\pdfbookmark[0]{Supplementary Material}{supplement}
\begin{center}
    {\LARGE\sffamily Supplementary Material\par}
\end{center}

\setcounter{section}{0}
\setcounter{figure}{0}
\setcounter{table}{0}
\setcounter{equation}{0}
\renewcommand{\thesection}{S\arabic{section}}
\renewcommand{\thefigure}{S\arabic{figure}}
\renewcommand{\thetable}{S\arabic{table}}
\renewcommand{\theequation}{S\arabic{equation}}
\renewcommand{\theHsection}{supp.\arabic{section}}
\renewcommand{\theHsubsection}{\theHsection.\arabic{subsection}}
\renewcommand{\theHsubsubsection}{\theHsubsection.\arabic{subsubsection}}
\renewcommand{\theHfigure}{supp.\arabic{figure}}
\renewcommand{\theHtable}{supp.\arabic{table}}
\renewcommand{\theHequation}{supp.\arabic{equation}}

\setlength{\emergencystretch}{2em}

In this supplementary material, we provide additional details and results for Mismatch Reveals Reliability
(MRR).
\Cref{sec:supp-reliability-proofs} proves Lemma~\ref{lem:unreliable-mass}, Proposition~\ref{prop:reliability-recovery}, and Proposition~\ref{prop:ranking-transfer} from Secs.~\ref{sec:reliability-estimation} and 3.5 of
the main paper.
We then introduce the ten multi-view feature-vector datasets, FG3D, and SUN R-D-T used in our experiments
in~\Cref{sec:datasets}.
Next, we detail the architectures of the feature encoders, classification heads, contextual reliability
estimator, and scenario-level fusion gate in~\Cref{sec:supp_architecture}.
Then, we describe the visual and textual degradation operators and the construction of hybrid test-time view
noise in~\Cref{sec:supp_implementation}.
Finally, we analyze additional experimental results under noisy correspondence, visual and multimodal quality
degradation, and hybrid noise, along with extended ablation results, in~\Cref{sec:supp-experiments},
complementing the experiments reported in the main paper.

\section{Proofs of the Reliability Results}
\label{sec:supp-reliability-proofs}

We use the notation of Secs.~\ref{sec:reliability-estimation}--\ref{sec:reliability-ranking-transfer} of the main paper. For sample $i$, $s_i^{(m)}$ indicates whether the
source class of view $m$ agrees with the target class, and $r_i^{(m)}$ is its predicted reliability. Let
$K_i=\sum_m s_i^{(m)}$, $R_i=\sum_m r_i^{(m)}$, $\mathbf q_i=\mathbf s_i/K_i$, and
$\boldsymbol\pi_i=\mathbf r_i/R_i$. For a test sample with noisy correspondence, its source classes determine
the same indicators. They are used only to evaluate the bounds after prediction. The distribution loss for
this sample is $\ell_{\mathrm{dist}}^{(i)}=D_{\mathrm{KL}}(\mathbf q_i\|\boldsymbol\pi_i)$, and the count loss
is $\ell_{\mathrm{count}}^{(i)}=((R_i-K_i)/M)^2$.

\subsection{Proof of Lemma 1}
Let $\mathcal T_i$ and $\mathcal U_i$ denote the sets of views with $s_i^{(m)}=1$ and $s_i^{(m)}=0$,
respectively.

\begin{proof}
    Let the normalized reliability mass assigned to the revealed task-consistent views be
    \begin{equation}
        \Pi_i(\mathcal{T}_i) = \sum_{m\in\mathcal{T}_i}\pi_i^{(m)}.
    \end{equation}

    If $\Pi_i(\mathcal{T}_i)=0$, then $\ell_{\mathrm{dist}}^{(i)}=+\infty$ because $\mathbf{q}_i$ assigns
    positive mass to $\mathcal{T}_i$, and the claim is immediate. Otherwise, since $\mathbf{q}_i$ is supported
    on $\mathcal{T}_i$, define the conditional distribution over all views by
    \begin{equation}
        \widetilde{\pi}_i^{(m)} =
        \begin{cases}
            \pi_i^{(m)}/\Pi_i(\mathcal{T}_i), & m\in\mathcal{T}_i,\\
            0, & m\in\mathcal{U}_i.
        \end{cases}
    \end{equation}

    Then
    \begin{equation}
        \ell_{\mathrm{dist}}^{(i)} =
        D_{\mathrm{KL}} \left( \mathbf{q}_i \middle\| \widetilde{\boldsymbol{\pi}}_i \right)
        - \log \Pi_i(\mathcal{T}_i) \geq -\log \Pi_i(\mathcal{T}_i),
    \end{equation}
    where the inequality follows from the non-negativity of KL divergence. Therefore,
    \begin{equation}
        \Pi_i(\mathcal{T}_i) \geq \exp\!\left( -\ell_{\mathrm{dist}}^{(i)} \right).
    \end{equation}

    Taking the complement gives
    \begin{equation}
        \sum_{m\in\mathcal{U}_i}\pi_i^{(m)} = 1-\Pi_i(\mathcal{T}_i)
        \leq 1-\exp\!\left( -\ell_{\mathrm{dist}}^{(i)} \right).
    \end{equation}

    Finally, $1-\exp(-x)\leq x$ for all $x\geq0$.
\end{proof}

\subsection{Proof of Proposition 2}
\begin{proof}
    Since $\mathbf{r}_i=R_i\boldsymbol{\pi}_i$ and $\mathbf{s}_i=K_i\mathbf{q}_i$, the triangle inequality
    gives
    \begin{equation}
        \begin{split}
            \left\| \mathbf{r}_i-\mathbf{s}_i \right\|_1
            &= \left\| R_i\boldsymbol{\pi}_i - K_i\mathbf{q}_i \right\|_1\\
            &\leq \left|R_i-K_i\right| + K_i \left\| \boldsymbol{\pi}_i-\mathbf{q}_i \right\|_1.
        \end{split}
    \end{equation}

    By the definition of $\ell_{\mathrm{count}}^{(i)}$,
    \begin{equation}
        \left|R_i-K_i\right| = M\sqrt{\ell_{\mathrm{count}}^{(i)}}.
    \end{equation}

    Pinsker's inequality yields
    \begin{equation}
        \begin{split}
            \left\| \boldsymbol{\pi}_i-\mathbf{q}_i \right\|_1
            &\leq \sqrt{ 2D_{\mathrm{KL}} \left( \mathbf{q}_i \middle\| \boldsymbol{\pi}_i \right) }\\
            &= \sqrt{ 2\ell_{\mathrm{dist}}^{(i)} }.
        \end{split}
    \end{equation}

    Combining these relations proves the stated bound. If both losses are zero, then
    $\boldsymbol{\pi}_i=\mathbf{q}_i$ and $R_i=K_i$. Therefore,
    \begin{equation}
        \mathbf{r}_i = R_i\boldsymbol{\pi}_i = K_i\mathbf{q}_i = \mathbf{s}_i.
    \end{equation}
    Conversely, if $\mathbf{r}_i=\mathbf{s}_i$, then $R_i=K_i$ and $\boldsymbol{\pi}_i=\mathbf{q}_i$, so both
    losses vanish.

    For the pairwise bound, take $a\in\mathcal T_i$ and $b\in\mathcal U_i$. Under $\mathbf q_i$, the pair has
    mass $1/K_i$ and conditional distribution $(1,0)$. Under $\boldsymbol\pi_i$, its conditional distribution
    is proportional to $(r_i^{(a)},r_i^{(b)})$. Grouping the two coordinates in the chain rule for KL
    divergence and keeping their conditional contribution gives
    \begin{equation}
        K_i\ell_{\mathrm{dist}}^{(i)} \ge \log\!\left(1+\frac{r_i^{(b)}}{r_i^{(a)}}\right).
    \end{equation}
    Hence a tie or reversal requires $K_i\ell_{\mathrm{dist}}^{(i)}\ge\log 2$. The threshold is sharp. In the
    normalized target distribution, split the mass $1/K_i$ of coordinate $a$ equally between $a$ and $b$ and
    keep all other coordinates fixed. The resulting allocation gives a tie with divergence $(\log 2)/K_i$ on
    the closed simplex, and strictly positive allocations can approach it. Finally, let
    $B_i=M\sqrt{\ell_{\mathrm{count}}^{(i)}}+K_i\sqrt{2\ell_{\mathrm{dist}}^{(i)}}$. Since
    $(1-r_i^{(a)})+r_i^{(b)}\le\|\mathbf r_i-\mathbf s_i\|_1$, the two losses give the raw-score margin
    $r_i^{(a)}-r_i^{(b)}\ge1-B_i$.
\end{proof}

\subsection{Proof of Proposition 3}
\label{sec:supp-proof-prop3}

\begin{proof}
    \textbf{Part 1: Discrepancy separation.}
    By the definition of $d^{(m)}$ in Sec.~\ref{sec:reliability-estimation} of the main paper and the symmetry $S(p,q)=S(q,p)$ of the
    symmetric KL divergence $S(p,q)=D_{\mathrm{KL}}(p\|q)+D_{\mathrm{KL}}(q\|p)$, subtracting $d^{(a)}$ from
    $d^{(b)}$ cancels the mutual term $S(p^{(a)},p^{(b)})$ identically:
    \begin{equation}
        \begin{split}
            \Delta_{ab}=d^{(b)}-d^{(a)}
            &=\frac{1}{M-1}\!\left(\sum_{v\neq b}S\!\big(p^{(b)},p^{(v)}\big)-\sum_{v\neq a}S\!\big(p^{(a)},p^{(v)}\big)\right)\\
            &=\frac{1}{M-1}\sum_{v\neq a,b}\Big(S\!\big(p^{(b)},p^{(v)}\big)-S\!\big(p^{(a)},p^{(v)}\big)\Big),
        \end{split}
    \end{equation}
    where the sum is $0$ when $M=2$. Consequently, $d^{(b)}>d^{(a)}$ holds if and only if the average
    symmetric KL divergence of view $b$ to the remaining views exceeds that of view $a$. Moreover, when a
    degraded view collapses to the uniform distribution $u=\frac{1}{C}\mathbf{1}_C$, we have
    $D_{\mathrm{KL}}(p^{(v)}\|u)=\sum_{c=1}^{C}p^{(v)}(c)\log(C\,p^{(v)}(c))=\log C-\mathcal{H}(p^{(v)})$ with
    Shannon entropy $\mathcal{H}(p^{(v)})=-\sum_{c=1}^{C}p^{(v)}(c)\log p^{(v)}(c)$, and hence
    \begin{equation}
        S\!\big(u,p^{(v)}\big) =\big(\log C-\mathcal{H}(p^{(v)})\big)+D_{\mathrm{KL}}\!\big(u\|p^{(v)}\big)>0
    \end{equation}
    for every non-uniform prediction $p^{(v)}$. Two exact cases illustrate when $\Delta_{ab}>0$ is guaranteed
    by Eq.~(\ref{eq:skl-separation}) of the main paper: (i) when a single view $b$ is corrupted ($K=M-1\ge 2$), every remaining
    view $v\neq a,b$ is clean, so $\Delta_{ab}>0$ holds strictly whenever
    $S(p^{(a)},p^{(v)})<S(p^{(b)},p^{(v)})$ for each remaining clean view $v$ (in particular, when all clean
    views share a prediction $p\neq p^{(b)}$, where $S(p^{(a)},p^{(v)})=0<S(p^{(b)},p)$); and (ii) when
    $K>M/2$ clean views share a prediction $p$ and all $M-K$ corrupted views share the same corrupted
    prediction $q\neq p$ (such as uniform collapse $q=u$), counting the $K-1$ remaining clean views and
    $M-K-1$ remaining corrupted views gives the exact identity $\Delta_{ab}=\frac{2K-M}{M-1}S(p,q)>0$. By
    contrast, under an even split ($K=M/2$) with identical collapse ($\Delta_{ab}=0$) or under multiple
    corrupted views of mixed severity (where a strongly opposing corrupted view can inflate the clean views'
    mean divergence above that of a mildly degraded view), $d^{(b)}>d^{(a)}$ is not universally guaranteed.
    For this reason, MRR does not rank views by $d^{(m)}$ alone, but feeds the full predictive distribution
    $p^{(m)}$ alongside $d^{(m)}$ in each token $t_D^{(m)}=[p_D^{(m)};d_D^{(m)}]$. Because raw visual or
    textual corruptions enter $f_{\phi}$ only through $\mathbf{T}_D$, mismatches and degradations can produce
    aligned relational cues in the shared token space.

    \textbf{Part 2: Probability-space ranking transfer.}
    Fix a degraded test instance $D$ with token matrix $\mathbf{T}_D$ and any noisy-correspondence reference
    sample $I$ with token matrix $\mathbf{T}_I$, $s_I^{(a)}=1$, and $s_I^{(b)}=0$. By Proposition~\ref{prop:reliability-recovery},
    \begin{equation}
        r_I^{(a)}-r_I^{(b)}\ge 1-B_I,
    \end{equation}
    where $B_I=M\sqrt{\ell_{\mathrm{count}}^{(I)}}+K_I\sqrt{2\ell_{\mathrm{dist}}^{(I)}}$. Since $f_{\phi}$ is
    $L$-Lipschitz with respect to the token matrix, both $|r_D^{(a)}-r_I^{(a)}|$ and $|r_D^{(b)}-r_I^{(b)}|$
    are bounded above by
    $\|f_{\phi}(\mathbf{T}_D)-f_{\phi}(\mathbf{T}_I)\|_{\infty}\le L\|\mathbf{T}_D-\mathbf{T}_I\|_{F}$.
    Applying the triangle inequality gives
    \begin{equation}
        \begin{split}
            r_D^{(a)}-r_D^{(b)}
            &=\big(r_I^{(a)}-r_I^{(b)}\big)+\big(r_D^{(a)}-r_I^{(a)}\big)-\big(r_D^{(b)}-r_I^{(b)}\big)\\
            &\ge\big(r_I^{(a)}-r_I^{(b)}\big)-\big|r_D^{(a)}-r_I^{(a)}\big|-\big|r_D^{(b)}-r_I^{(b)}\big|\\
            &\ge 1-B_I-2L\,\|\mathbf{T}_D-\mathbf{T}_I\|_{F}.
        \end{split}
    \end{equation}
    Hence $2L\|\mathbf{T}_D-\mathbf{T}_I\|_{F}<1-B_I$ implies $r_D^{(a)}>r_D^{(b)}$. Finally, under the
    adaptive fusion rule in Sec.~\ref{sec:adaptive-fusion} of the main paper, the fusion weight of view $m$ is
    $(1-\alpha_{\mathcal{T}})/M+\alpha_{\mathcal{T}}r_D^{(m)}$, so views $a$ and $b$ differ in fusion weight
    by $\alpha_{\mathcal{T}}(r_D^{(a)}-r_D^{(b)})>0$ whenever $r_D^{(a)}>r_D^{(b)}$ and
    $\alpha_{\mathcal{T}}>0$.
\end{proof}

\section{Dataset Details}
\label{sec:datasets}

\subsection{Multi-view Feature-vector Datasets}
\label{sec:feature-data}

\Cref{feature-datasets-details} summarizes the numbers of categories and samples and the dimensions of the
feature views for the ten feature-vector datasets used in the main paper. Each dataset is stratified into
training and test sets at an 8:2 ratio. Dataset-specific descriptions are provided below.

\begin{table}[H]
    \caption{Statistics of the multi-view feature-vector datasets used in the experiments. Each dataset is
        stratified into training and test sets at an 8:2 ratio.}
    \label{feature-datasets-details}
    \centering
    \begin{adjustbox}{max width=\linewidth}
        \begin{tabular}{l|c|c|c}
            \specialrule{1.0pt}{0pt}{0.0pt}
            \textbf{Datasets} & \textbf{Categories} & \textbf{Samples} & \textbf{Dimensions}\\
            \specialrule{0.5pt}{0.0pt}{0.5pt}
            \specialrule{0.5pt}{0.5pt}{0.5pt}
            Caltech~\cite{fei2004learning} & 7 & 1,400 & [40, 254, 1984, 512, 928]\\
            Leaves~\cite{mallah2013plant} & 100 & 1,600 & [64, 64, 64]\\
            HW~\cite{uci1998multiplefeatures} & 10 & 2,000 & [240, 76, 216, 47, 64, 6]\\
            LandUse~\cite{yang2010bag} & 21 & 2,100 & [20, 59, 40]\\
            Scene~\cite{lazebnik2006beyond} & 15 & 4,485 & [20, 59, 40]\\
            CCV~\cite{jiang2011consumer} & 20 & 6,773 & [20, 20, 20]\\
            Fashion~\cite{xiao2017fashion} & 10 & 10,000 & [784, 784, 784]\\
            NUS~\cite{chua2009nuswide} & 31 & 30,000 & [65, 226, 145, 74, 129]\\
            AWA~\cite{lampert2009learning} & 50 & 30,475 & [2688, 2000, 252, 2000, 2000, 2000]\\
            YTF~\cite{wolf2011face} & 31 & 101,499 & [64, 512, 64, 647, 838]\\
            \specialrule{1pt}{0pt}{0pt}
        \end{tabular}
    \end{adjustbox}
\end{table}

\textbf{Caltech}~\cite{fei2004learning} is an object-recognition benchmark derived from Caltech-101. We use
the seven-class subset containing 1,400 images. Each image is represented by five feature views: WM, CENTRIST,
local binary patterns (LBP), GIST, and histograms of oriented gradients (HOG). These descriptors provide
different representations of image appearance and structure.

\textbf{Leaves}~\cite{mallah2013plant} is a plant-classification benchmark containing 1,600 leaf images from
100 plant classes. Its three views describe leaf texture, shape, and margin, respectively, using a texture
histogram, a shape descriptor, and a fine-scale margin descriptor. Each view is represented by a
64-dimensional vector. The benchmark therefore combines three complementary descriptions of the same leaf for
plant classification.

\textbf{HW}~\cite{uci1998multiplefeatures} contains 2,000 handwritten-digit samples, with 200 examples for
each of the ten digits. Its six views comprise pixel averages in $2\times3$ windows, Fourier coefficients of
character shapes, profile correlations, Zernike moments, Karhunen--Lo\`eve coefficients, and morphological
features. Their respective dimensions are $240$, $76$, $216$, $47$, $64$, and $6$, matching the input-view
order in our experiments.

\textbf{LandUse}~\cite{yang2010bag} contains 2,100 remote-sensing images from 21 land-use classes. We use its
three-view feature representation based on GIST, pyramid histograms of oriented gradients (PHOG), and LBP.
This benchmark evaluates recognition of land-use categories from multiple visual descriptions of each scene.

\textbf{Scene}~\cite{lazebnik2006beyond} contains 4,485 images covering 15 indoor and outdoor scene
categories. As in LandUse, its three feature views are based on GIST, PHOG, and LBP. The views describe
different aspects of scene appearance and provide a feature-level benchmark for recognizing natural scenes.

\textbf{CCV}~\cite{jiang2011consumer} is a video-classification benchmark containing 6,773 video samples from
20 categories. Its three views use bag-of-words representations derived from space--time interest points
(STIP), scale-invariant feature transform (SIFT) descriptors, and Mel-frequency cepstral coefficients (MFCC).
We use the supplied 20-dimensional representation for each view, combining motion, visual appearance, and
audio information for video classification.

\textbf{Fashion}~\cite{xiao2017fashion} uses the 10,000-image test subset of Fashion-MNIST, covering ten
clothing categories, to construct a three-view benchmark. The first view is the original image; the second and
third views are formed by randomly selecting images from the same category. Each $28\times28$ grayscale image
is flattened into a 784-dimensional vector. The views thus share a class label while potentially depicting
different instances.

\textbf{NUS}~\cite{chua2009nuswide} is an object-recognition subset of the web-image dataset NUS-WIDE,
containing 30,000 images from 31 categories. The five views use color histograms, color moments, color
correlograms, edge-direction histograms, and wavelet-texture features. We retain the supplied feature matrices
and their provided category labels for classification.

\textbf{AWA}~\cite{lampert2009learning} is an animal-classification benchmark containing 30,475 images from 50
animal categories. We use six visual feature views: color histograms, local self-similarity, PHOG, SIFT, color
SIFT, and SURF. Our evaluation uses the animal-category labels in the common stratified classification
protocol.

\textbf{YTF}~\cite{wolf2011face} is the selected multi-view face-recognition benchmark derived from YouTube
Faces. The version used here contains 101,499 samples from 31 identities and provides five feature views
extracted from video frames. Their dimensions are $64$, $512$, $64$, $647$, and $838$. We use these supplied
representations and identity labels, making this the largest feature benchmark in our evaluation by sample
count.

\subsection{FG3D}
\label{sec:fg3d-data}

FG3D~\cite{liu2021fg3d} is a fine-grained 3D shape benchmark with three category-specific classification
tasks: Airplane, Car, and Chair. Airplane contains 4,173 shapes from 13 fine-grained classes, with 3,441
training and 732 test shapes; Car contains 8,325 shapes from 20 classes, with 7,010 training and 1,315 test
shapes; and Chair contains 13,054 shapes from 33 classes, with 11,124 training and 1,930 test shapes. We
retain these official splits and evaluate the three tasks separately. Every shape is rendered from 12 azimuths
spaced at $30^\circ$ intervals. We select four approximately orthogonal views at $0^\circ$, $90^\circ$,
$180^\circ$, and $270^\circ$, corresponding to the one-based view indices $[1,4,7,10]$. All four images depict
the same object from different directions, providing complementary evidence about its geometry. Unlike the
feature benchmarks, FG3D supplies raw multi-view images and therefore allows us to evaluate both
correspondence mismatch and visual degradation in fine-grained recognition.

\subsection{SUN R-D-T}
\label{sec:sun-data}

SUN R-D-T~\cite{BML} extends the 19-class scene-recognition subset of SUN
RGB-D~\cite{song2015sunrgbd,SUN1,SUN2,SUN3} with a text view. It contains 9,504 scenes and retains the fixed
split of 4,845 training and 4,659 test examples. Each scene consists of an RGB image, its corresponding depth
image, and an English description generated from the RGB image using Qwen3-VL-32B-Instruct~\cite{QWEN3}.
Following the construction in~\cite{BML}, the generation prompt requests descriptions of visible objects,
attributes, and spatial relations while prohibiting scene-category names and unsupported guesses. RGB provides
appearance information, depth describes spatial structure, and text summarizes visible semantic content. We
reuse the constructed descriptions and preserve the RGB--depth--text view order. This benchmark extends the
evaluation to heterogeneous modalities, including textual degradation alongside visual corruption and
correspondence mismatch.

\begin{table}[t]
    \centering
    \caption{Network architecture of the feature-vector backbone, contextual reliability estimator, and fusion
        gate. $d_m$ and $C$ denote the input dimension of view $m$ and the number of classes, respectively.
        The Transformer has $L=2$ layers for feature-vector datasets and $L=3$ for FG3D and SUN R-D-T.
        Operations are listed in execution order.}
    \label{tab:supp_architecture}
    \begin{adjustbox}{max width=\linewidth}
        \begin{tabular}{@{}c@{}}
            \specialrule{1.0pt}{1pt}{1pt}

            \textbf{Feature Encoder (one per view)} \\
            \specialrule{0.5pt}{0pt}{0pt}
            Linear($d_m$, 1024), BatchNorm, ReLU, Dropout(0.5) \\
            Linear(1024, 1024), BatchNorm, ReLU, Dropout(0.5) \\
            Linear(1024, 1024), BatchNorm, ReLU, Dropout(0.5) \\
            Linear(1024, 256) \\
            \specialrule{0.65pt}{1.4pt}{1.4pt}

            \textbf{Classification Head (one per view)} \\
            \specialrule{0.5pt}{0pt}{0pt}
            Linear(256, $C$) \\
            \specialrule{0.65pt}{1.4pt}{1.4pt}

            \textbf{Contextual Reliability Estimator} \\
            \specialrule{0.5pt}{0pt}{0pt}
            Linear($C+1$, 128), LayerNorm, GELU, Dropout(0.2) \\
            $L\times$ Pre-normalization Transformer Encoder \\
            (128 dimensions, 4 heads, feed-forward: $128\!\rightarrow\!256\!\rightarrow\!128$) \\
            (GELU, Dropout(0.2), residual connections) \\
            LayerNorm, Linear(128, 128), GELU, Dropout(0.2) \\
            Linear(128, 1), Sigmoid \\
            \specialrule{0.65pt}{1.4pt}{1.4pt}

            \textbf{Scenario-level Fusion Gate} \\
            \specialrule{0.5pt}{0pt}{0pt}
            Linear(2, 16), GELU \\
            Linear(16, 1), Sigmoid \\
            \specialrule{1.0pt}{1pt}{1pt}
        \end{tabular}
    \end{adjustbox}
\end{table}

\section{Network Architectures}
\label{sec:supp_architecture}

\subsection{Feature-vector Backbone}

Each feature view has an independent encoder and classification head, as detailed
in~\Cref{tab:supp_architecture}. Let $d_m$ denote the input dimension of view $m$ and $C$ the number of
classes. The encoder maps the original feature vector to a 256-dimensional representation through four fully
connected layers. Batch normalization, ReLU, and dropout with probability 0.5 follow each of the first three
layers, and the last layer is a linear projection. After that, a separate linear head maps the encoded
representation to $C$ class logits. Encoder and classifier parameters are not shared across views. The same
architecture is used for all ten feature-vector datasets, with only $d_m$, $C$, and the number of
view-specific branches changing across datasets.

\subsection{Contextual Reliability Estimator and Fusion Gate}

The contextual reliability estimator constructs a token for each view by concatenating its predictive
distribution with its mean symmetric Kullback--Leibler (KL) discrepancy with the other views. As detailed
in~\Cref{tab:supp_architecture}, a shared linear projection maps each token to 128 dimensions, followed by
layer normalization, GELU, and dropout with probability 0.2. The projected tokens pass through a Transformer
encoder that applies layer normalization before each attention and feed-forward block. Each layer uses four
attention heads and a feed-forward network with 256 hidden units. We use two Transformer layers for the
feature-vector datasets and three for FG3D and SUN R-D-T. By jointly processing the view tokens, the encoder
incorporates cross-view context into their representations. A shared prediction head then produces one sigmoid
reliability score per view.
On the other hand, the scenario-level fusion gate supports the hesitation-aware adaptive fusion introduced in
the main paper. It takes the mean and population standard deviation of the normalized reliability-allocation
entropies across all samples in a scenario and predicts a shared fusion coefficient. As summarized
in~\Cref{tab:supp_architecture}, the gate consists of two fully connected layers with two input units, 16
hidden units, and one output unit. GELU is applied between the two layers, and a sigmoid output constrains the
fusion coefficient to the unit interval.

\section{Protocol of Quality Degradation and Hybrid Noise}
\label{sec:supp_implementation}

For test-time view quality degradation, the marked visual observations are transformed following
ImageNet-C~\cite{hendrycks2019benchmarking}. We consider eleven visual degradations from three categories:
noise, including \texttt{Gaussian noise}, \texttt{shot noise}, and \texttt{impulse noise}; blur, including
\texttt{defocus blur}, \texttt{glass blur}, \texttt{motion blur}, and \texttt{zoom blur}; and digital
distortions, including \texttt{contrast}, \texttt{pixelate}, \texttt{elastic}, and \texttt{JPEG}.

For textual views in SUN R-D-T, we consider \texttt{Word Replacement}~\cite{QMF} and \texttt{Text Truncation}.
\texttt{Word Replacement} independently replaces each whitespace-delimited word with the placeholder
``\texttt{\_}'' with probability 0.5. For a description containing $L$ words, \texttt{Text Truncation} removes
either the first or last $\lceil L/2\rceil$ words with equal probability, retaining the remaining
$\lfloor L/2\rfloor$ words. Each visual degradation is evaluated separately in combination with either
\texttt{Word Replacement} or \texttt{Text Truncation}. The visual operator is applied only when an RGB or
depth view is marked, whereas the corresponding text operator is applied only when the text view is marked.

For hybrid test-time view noise, half of the marked view positions undergo noisy correspondence, while the
remaining positions undergo quality degradation. The degradation operators are assigned in balanced
proportions over the eleven visual types for FG3D, or the eleven visual and two textual types for SUN R-D-T,
subject to integer rounding and modality compatibility. FG3D retains two marked views per selected object,
allowing different noise types within the same object, whereas SUN R-D-T retains one marked view per selected
scene.

\subsection{Examples of Quality Degradation}
\label{sec:supp-degradation-examples}

\begin{figure*}[p]
    \centering
    \includegraphics[width=\textwidth]{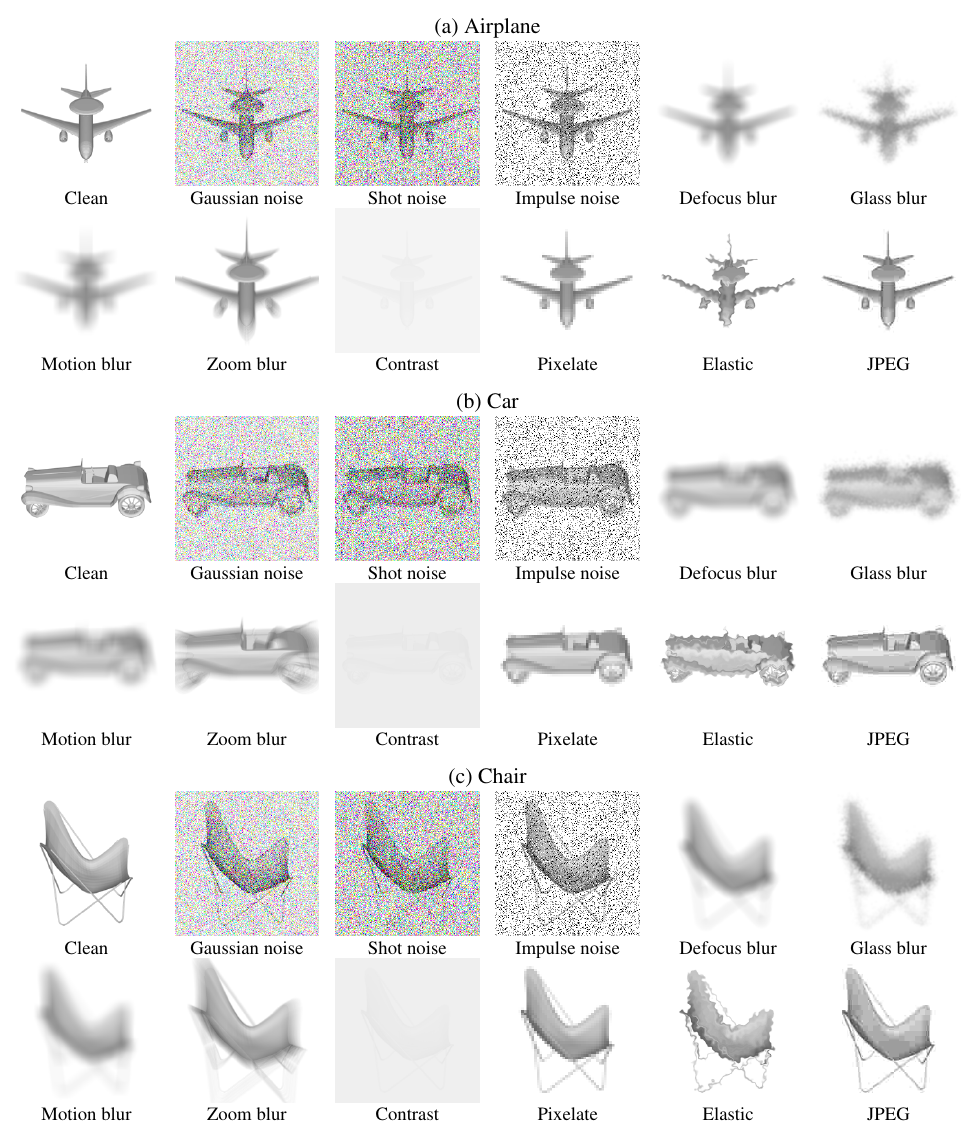}
    \caption{Examples of the eleven visual quality degradations on FG3D. One shape is shown for each category:
        (a) Airplane, (b) Car, and (c) Chair. Each pair of rows presents the clean reference and its eleven
        degraded versions in the same order.}
    \label{fig:supp-visual-degradation-examples}
\end{figure*}

\begin{figure*}[!t]
    \centering
    \includegraphics[width=\textwidth]{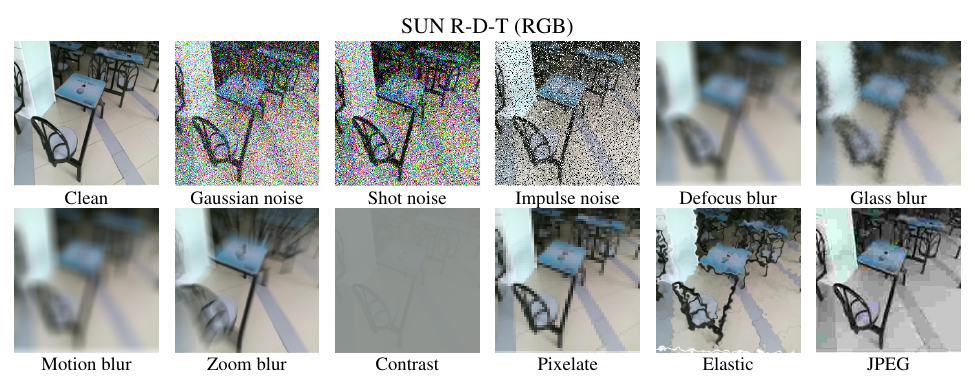}
    \caption{Examples of the eleven visual quality degradations on a SUN R-D-T RGB view. The same scene is
        used for the clean reference and all degraded versions. The visual operators also apply to marked
        depth views in the evaluation protocol.}
    \label{fig:supp-sun-degradation-examples}
\end{figure*}

\Cref{fig:supp-visual-degradation-examples,fig:supp-sun-degradation-examples} illustrate all eleven visual
degradation operators using one fixed view from each of the three FG3D categories---Airplane, Car, and
Chair---and one fixed SUN R-D-T RGB view. Each clean reference and its degraded versions depict the same
sample, allowing direct comparison of the changes in appearance. \Cref{fig:supp-text-degradation-examples}
applies the two textual operators to the original description of the same SUN R-D-T scene. These examples
illustrate individual operators, and the view-selection rules for the experiments remain as specified above.

\begin{figure*}[!t]
    \centering
    \begin{tcolorbox}[
        enhanced,width=\textwidth,colback=black!2,colframe=black!65,
        boxrule=0.7pt,arc=2.5mm,left=10pt,right=10pt,top=8pt,bottom=8pt,
        before skip=0pt,after skip=0pt
    ]
        \small\raggedright
        \textbf{\textit{Original description}}\par\smallskip
        Multiple black metal tables with blue printed tops and matching chairs are arranged on a tiled floor
        with gray and beige stripes; chairs have curved backrests and circular seats.
    \end{tcolorbox}
    \vspace{5pt}
    \begin{tcolorbox}[
        enhanced,width=\textwidth,colback=black!2,colframe=black!65,
        boxrule=0.7pt,arc=2.5mm,left=10pt,right=10pt,top=8pt,bottom=8pt,
        before skip=0pt,after skip=0pt
    ]
        \small\raggedright
        \textbf{\textit{Word Replacement}}\par\smallskip
        Multiple \_ \_ \_ with blue printed tops and matching chairs \_ arranged \_ a \_ floor with \_ \_ \_
        \_ chairs have curved \_ and circular seats.
    \end{tcolorbox}
    \vspace{5pt}
    \begin{tcolorbox}[
        enhanced,width=\textwidth,colback=black!2,colframe=black!65,
        boxrule=0.7pt,arc=2.5mm,left=10pt,right=10pt,top=8pt,bottom=8pt,
        before skip=0pt,after skip=0pt
    ]
        \small\raggedright
        \textbf{\textit{Text Truncation}}\par\smallskip
        Multiple black metal tables with blue printed tops and matching chairs are arranged on
    \end{tcolorbox}
    \vspace{4pt}
    \caption{Examples of textual quality degradation using the original description of the SUN R-D-T scene in
        \Cref{fig:supp-sun-degradation-examples}. \texttt{Word Replacement} independently substitutes each
        word with \texttt{\_} with probability~0.5. \texttt{Text Truncation} removes either the first or last
        $\lceil L/2\rceil$ words (the shown realization retains the first $\lfloor L/2\rfloor$ words).}
    \label{fig:supp-text-degradation-examples}
\end{figure*}

\section{Additional Experimental Results and Analysis}
\label{sec:supp-experiments}

We evaluate view reliability rankings and report complete noise-ratio sweeps, additional quality degradations,
and extended loss ablations to complement the main paper. Performance differences are stated in absolute
percentage points. Ranking evaluations and unified noisy-correspondence and hybrid-noise ablations retain mean
$\pm$ std across seeds, while multi-dataset and multi-operator summary matrices report seed-averaged means
across all eleven noise rates for readability (complete per-rate records will be released with the code).

\subsection{View Reliability Rankings}
\label{sec:supp-ranking-evaluation}
\subsubsection{Test-time noisy correspondence}
We evaluate Proposition~\ref{prop:reliability-recovery} on the full FG3D and SUN R-D-T test sets at a sample perturbation rate of $100\%$.
For each sample containing at least one task-inconsistent view ($K_i<M$), we use the known source labels to
check the threshold $K_i\ell_{\mathrm{dist}}^{(i)}<\log 2$ after prediction. The threshold holds for
$(87.37\pm0.45)\%$ of these samples on FG3D and $(91.47\pm0.46)\%$ on SUN R-D-T. The observed fractions of
samples in which every consistent view strictly outranks every inconsistent view are $(91.94\pm0.27)\%$ and
$(92.90\pm0.44)\%$, respectively. We report the mean and sample standard deviation over five seeds, pooling
the three FG3D categories within each seed.

\subsubsection{Test-time quality degradation}
To evaluate the within-instance reliability rankings discussed in Secs.~\ref{sec:reliability-ranking-transfer} and \ref{sec:reliability-visualization} of the main paper, we use
the full FG3D and SUN R-D-T test sets across all eleven visual operators on FG3D and all twenty-two
visual--text conditions on SUN R-D-T at a sample perturbation rate of $100\%$. In each sample, the
intervention mask identifies clean--degraded pairs $(a,b)$. We select pairs satisfying
$p_D^{(a)}(y)>p_D^{(b)}(y)$ and measure the fraction satisfying $r_D^{(a)}>r_D^{(b)}$. This fraction is
$(66.02\pm2.58)\%$ on FG3D and $(78.20\pm0.72)\%$ on SUN R-D-T. For pairs with a true-class probability gap of
at least $0.10$, it rises to $(70.90\pm2.03)\%$ and $(83.72\pm0.95)\%$, respectively. On pairs where the clean
view predicts the true class while the degraded view misclassifies, the ranking rate reaches
$(83.10\pm1.07)\%$ on FG3D (mean score $0.802$ versus $0.474$) and $(87.92\pm0.80)\%$ on SUN R-D-T ($0.927$
versus $0.254$). Meanwhile, $(48.16\pm1.90)\%$ of FG3D positive-gap pairs and $(25.67\pm0.58)\%$ of SUN R-D-T
positive-gap pairs are mild degradations where both views still predict the true class, on which MRR assigns
similarly high scores to both views ($0.876$ versus $0.838$ on FG3D; $0.983$ versus $0.891$ on SUN R-D-T). We
average rates equally across degradation conditions and, for FG3D, categories within each seed, then report
the mean and sample standard deviation over five seeds.

We further examine the token-space transfer relationship in Proposition~\ref{prop:ranking-transfer} on all unfiltered clean--degraded
pairs (without requiring $p_D^{(a)}(y)>p_D^{(b)}(y)$), where the overall ranking rate is $(64.06\pm1.94)\%$ on
FG3D and $(72.11\pm0.79)\%$ on SUN R-D-T. Using the same-seed noisy-correspondence samples with positive
Proposition~\ref{prop:reliability-recovery} margin ($B_I<1$) as references, we compute each pair's minimum token distance
$\min_I\|\mathbf{T}_D-\mathbf{T}_I\|_{F}$ (from the estimator's input probability tokens) and partition all
unfiltered pairs into quartiles from farthest (Q4) to closest (Q1). The empirical ranking rate increases
monotonically with token proximity: from $(50.72\pm3.15)\%$ (Q4) through $(56.45\pm2.30)\%$ (Q3) and
$(67.22\pm2.00)\%$ (Q2) to $(81.82\pm0.99)\%$ (Q1) on FG3D, and from $(44.68\pm1.29)\%$ (Q4) through
$(62.78\pm1.38)\%$ (Q3) and $(83.74\pm1.13)\%$ (Q2) to $(97.25\pm0.43)\%$ (Q1) on SUN R-D-T (reaching
$(83.80\pm1.35)\%$ and $(97.99\pm0.24)\%$ in the lowest quartile of the margin-normalized ratio
$\|\mathbf{T}_D-\mathbf{T}_I\|_{F}/(1-B_I)$).

\setlength{\abovecaptionskip}{4pt}
\setlength{\textfloatsep}{11pt plus 2pt minus 2pt}
\setlength{\floatsep}{10pt plus 2pt minus 2pt}

\subsection{Complete Results under Noisy Correspondence}
\label{sec:supp-nc}

Table~\ref{tab:compact-mv-nc} summarizes the complete noisy-correspondence results across all eleven noise
rates (0\%--100\%) and all ten multi-view feature-vector datasets. Panel~(a) confirms that MRR's average
margin over BML grows steadily with the noise rate: the two methods are nearly tied at 10\% ($80.22\%$ versus
$80.23\%$), whereas MRR leads by $0.34$, $0.69$, $1.48$, and $1.60$ points at $40\%$, $60\%$, $90\%$, and
$100\%$ noise, respectively. Across all eleven noise rates (Panel~(b)), MRR attains the highest overall mean
($77.02\%$ versus $76.36\%$ for BML) and leads on nine of the ten datasets, with the largest full-sweep
improvements on LandUse ($+1.87$ points) and NUS ($+1.75$ points).

\begin{table}[!htbp]
    \centering
    \caption{Complete test-time view noisy correspondence results on the ten multi-view feature-vector
        datasets (mean accuracy in \% across ten seeds). Panel~(a) shows the complete noise-rate sweep
        averaged over all ten datasets; Panel~(b) shows per-dataset accuracy averaged over all eleven noise
        rates from 0\% to 100\%. Best and second-best entries are shown in \best{bold} and
        \second{underlined}, respectively.}
    \label{tab:compact-mv-nc}
    \begin{adjustbox}{width=\linewidth}
        \renewcommand{\arraystretch}{1.06}
        \setlength{\tabcolsep}{2.5pt}
        \begin{tabular}{@{}l|*{11}{w{c}{26pt}}|c@{}}
            \specialrule{1.0pt}{0pt}{1.5pt}
            \multicolumn{13}{c}{\textbf{(a) Complete Noise-Rate Sweep (Averaged across Ten Datasets)}} \\
            \specialrule{0.5pt}{0.5pt}{0.5pt}
            \textbf{Method} & \textbf{0\%} & \textbf{10\%} & \textbf{20\%} & \textbf{30\%} & \textbf{40\%} & \textbf{50\%} & \textbf{60\%} & \textbf{70\%} & \textbf{80\%} & \textbf{90\%} & \textbf{100\%} & \textbf{Avg.} \\
            \specialrule{0.5pt}{0.5pt}{0.5pt}
            TMC~\cite{TMC}~(ICLR'21) & 70.04 & 68.12 & 66.06 & 63.98 & 62.23 & 60.16 & 58.10 & 56.20 & 53.92 & 51.93 & 49.95 & 60.06 \\
            UIMC~\cite{UIMC}~(CVPR'23) & 71.57 & 69.92 & 68.08 & 66.39 & 64.77 & 62.99 & 61.43 & 59.57 & 57.83 & 56.38 & 54.21 & 63.01 \\
            ECML~\cite{ECML}~(AAAI'24) & 66.08 & 64.19 & 62.21 & 60.17 & 58.31 & 56.42 & 54.40 & 52.33 & 50.17 & 48.15 & 46.20 & 56.24 \\
            CCML~\cite{CCML}~(ACM MM'24) & 65.21 & 63.21 & 61.00 & 58.80 & 56.98 & 54.85 & 52.77 & 50.66 & 48.47 & 46.31 & 44.27 & 54.77 \\
            MAMC~\cite{MAMC}~(ICLR'25) & 75.73 & 74.27 & 72.76 & 71.25 & 69.69 & 68.28 & 66.73 & 65.28 & 64.03 & 62.23 & 60.86 & 68.28 \\
            ETF~\cite{ETF}~(ICML'25) & 73.62 & 71.23 & 68.90 & 66.49 & 64.50 & 62.31 & 60.08 & 57.83 & 55.49 & 53.04 & 51.02 & 62.23 \\
            TMCEK~\cite{TMCEK}~(ICML'25) & 66.34 & 64.40 & 62.36 & 60.46 & 58.42 & 56.45 & 54.45 & 52.50 & 50.32 & 48.09 & 46.31 & 56.37 \\
            FUML~\cite{FUML}~(ICML'25) & 76.09 & 74.97 & 73.82 & 72.74 & 71.66 & 70.27 & 69.31 & 68.13 & 67.09 & 65.94 & 64.71 & 70.43 \\
            RML~\cite{RML}~(ICCV'25) & 76.47 & 74.69 & 72.83 & 70.94 & 69.17 & 67.42 & 65.73 & 63.67 & 61.98 & 59.88 & 58.21 & 67.36 \\
            GTMC-HOA~\cite{GTMC-HOA}~(TMM'26) & 74.53 & 71.86 & 69.31 & 66.38 & 63.94 & 61.28 & 58.64 & 55.87 & 53.26 & 50.21 & 47.91 & 61.20 \\
            TMLC~\cite{TMLC}~(AAAI'26) & 66.45 & 64.75 & 62.89 & 61.18 & 59.56 & 57.72 & 55.97 & 54.28 & 52.37 & 50.76 & 48.89 & 57.71 \\
            BML~\cite{BML}~(CVPR'26) & \second{81.12} & \best{80.23} & \second{79.26} & \second{78.33} & \second{77.29} & \second{76.37} & \second{75.42} & \second{74.36} & \second{73.45} & \second{72.51} & \second{71.61} & \second{76.36} \\
            \textbf{MRR (Ours)} & \best{81.17} & \second{80.22} & \best{79.33} & \best{78.55} & \best{77.63} & \best{76.96} & \best{76.11} & \best{75.42} & \best{74.67} & \best{73.99} & \best{73.21} & \best{77.02} \\
            \specialrule{1.0pt}{0pt}{0pt}
        \end{tabular}
    \end{adjustbox}
    \par\vspace{6pt}\noindent
    \begin{adjustbox}{width=\linewidth}
        \renewcommand{\arraystretch}{1.06}
        \setlength{\tabcolsep}{2.5pt}
        \begin{tabular}{@{}l|w{c}{31pt}w{c}{29pt}w{c}{25pt}w{c}{36pt}w{c}{30pt}w{c}{26pt}w{c}{33pt}*{3}{w{c}{27pt}}|c@{}}
            \specialrule{1.0pt}{0pt}{1.5pt}
            \multicolumn{12}{c}{\textbf{(b) Per-Dataset Accuracy (Averaged over 0\%--100\% Noise Rates)}} \\
            \specialrule{0.5pt}{0.5pt}{0.5pt}
            \textbf{Method} & \textbf{Caltech} & \textbf{Leaves} & \textbf{HW} & \textbf{LandUse} & \textbf{Scene} & \textbf{CCV} & \textbf{Fashion} & \textbf{NUS} & \textbf{AWA} & \textbf{YTF} & \textbf{Avg.} \\
            \specialrule{0.5pt}{0.5pt}{0.5pt}
            TMC~\cite{TMC}~(ICLR'21) & 86.75 & 79.27 & 82.99 & 39.79 & 61.80 & 38.81 & 84.07 & 34.57 & 29.05 & 63.51 & 60.06 \\
            UIMC~\cite{UIMC}~(CVPR'23) & 92.98 & 77.98 & 88.75 & 42.74 & 63.30 & 39.70 & 91.51 & 35.58 & 28.76 & 68.80 & 63.01 \\
            ECML~\cite{ECML}~(AAAI'24) & 82.52 & 77.33 & 80.97 & 38.49 & 60.46 & 37.38 & 82.19 & 31.24 & 26.04 & 45.76 & 56.24 \\
            CCML~\cite{CCML}~(ACM MM'24) & 81.56 & 78.77 & 78.96 & 35.29 & 60.67 & 37.13 & 82.91 & 32.57 & 24.03 & 35.85 & 54.77 \\
            MAMC~\cite{MAMC}~(ICLR'25) & 96.45 & 73.91 & 96.36 & 62.78 & 74.03 & 46.47 & 95.94 & 38.57 & 21.82 & 76.51 & 68.28 \\
            ETF~\cite{ETF}~(ICML'25) & 86.07 & 79.07 & 81.18 & 38.88 & 63.13 & 40.85 & 88.47 & 38.49 & 37.00 & 69.13 & 62.23 \\
            TMCEK~\cite{TMCEK}~(ICML'25) & 82.92 & 77.34 & 79.55 & 38.79 & 61.15 & 37.64 & 81.93 & 31.26 & 26.57 & 46.58 & 56.37 \\
            FUML~\cite{FUML}~(ICML'25) & 85.81 & 94.66 & 95.47 & 68.99 & 73.96 & 42.06 & 95.38 & 42.63 & 31.36 & 73.98 & 70.43 \\
            RML~\cite{RML}~(ICCV'25) & 85.43 & 86.84 & 88.00 & 65.52 & 69.12 & 41.29 & 90.99 & 37.53 & 32.88 & 76.04 & 67.36 \\
            GTMC-HOA~\cite{GTMC-HOA}~(TMM'26) & 82.36 & 72.48 & 79.47 & 51.72 & 65.15 & 41.35 & 87.60 & 35.18 & 26.91 & 69.77 & 61.20 \\
            TMLC~\cite{TMLC}~(AAAI'26) & 89.58 & 79.13 & 88.29 & 42.01 & 61.61 & 38.90 & 82.65 & 25.26 & 25.17 & 44.51 & 57.71 \\
            BML~\cite{BML}~(CVPR'26) & \second{96.84} & \second{96.75} & \second{97.20} & \second{75.21} & \second{78.76} & \second{51.90} & \second{96.46} & \second{45.92} & \best{40.50} & \second{84.07} & \second{76.36} \\
            \textbf{MRR (Ours)} & \best{97.11} & \best{97.42} & \best{97.44} & \best{77.07} & \best{78.93} & \best{52.92} & \best{96.85} & \best{47.67} & \second{40.46} & \best{84.36} & \best{77.02} \\
            \specialrule{1.0pt}{0pt}{0pt}
        \end{tabular}
    \end{adjustbox}
\end{table}

\subsection{Generalization to Visual Quality Degradation}
\label{sec:supp-fg3d-degradation}

Table~\ref{tab:compact-fg3d-de} consolidates FG3D results across all eleven visual degradation operators
(stochastic noise, blur, \texttt{contrast}, \texttt{pixelate}, \texttt{elastic}, and \texttt{JPEG}). MRR
achieves the highest eleven-rate average accuracy and Macro-F1 under every operator. For \texttt{Gaussian},
\texttt{shot}, and \texttt{impulse} noise, MRR obtains $86.21\%$, $85.88\%$, and $86.07\%$ average Acc,
exceeding the strongest competing baseline (TMLC) by $1.33$, $1.41$, and $1.64$ points, with even larger gains
in Macro-F1. Across all eleven operators combined, MRR attains $86.35\%$ average Acc ($85.11\%$ at $100\%$
noise) and $85.52\%$ average Macro-F1 ($84.21\%$ at $100\%$ noise), outperforming TMLC by $1.33$ points in
average Acc and $2.60$ points in average Macro-F1.

\begin{table}[!htbp]
    \centering
    \caption{Complete test-time view quality degradation results on FG3D across all eleven visual operators.
        Each operator column reports the five-seed mean (\%) averaged over all eleven noise rates
        (0\%--100\%); \textbf{Avg.} and \textbf{@100\%} report the equal-weighted averages across all eleven
        operators over all rates and at the 100\% perturbation rate, respectively.}
    \label{tab:compact-fg3d-de}
    \begin{adjustbox}{width=\linewidth}
        \renewcommand{\arraystretch}{1.06}
        \setlength{\tabcolsep}{2.75pt}
        \begin{tabular}{@{}c|l|ccc|cccc|cccc|cc@{}}
            \specialrule{1.0pt}{0pt}{1.5pt}
            \multirow{2}{*}{\textbf{Metric}} & \multirow{2}{*}{\textbf{Method}} & \multicolumn{3}{c|}{\textbf{Noise}} & \multicolumn{4}{c|}{\textbf{Blur}} & \multicolumn{4}{c|}{\textbf{Digital}} & \multicolumn{2}{c}{\textbf{Overall}} \\
            \cline{3-15}
            &  & \textbf{Gauss.} & \textbf{Shot} & \textbf{Imp.} & \textbf{Defoc.} & \textbf{Glass} & \textbf{Mot.} & \textbf{Zoom} & \textbf{Contr.} & \textbf{Pixel.} & \textbf{Elast.} & \textbf{JPEG} & \textbf{Avg.} & \textbf{@100\%} \\
            \specialrule{0.5pt}{0.5pt}{0.5pt}
            \multirow{11}{*}{Acc.} & TMC~\cite{TMC}~(ICLR'21) & 83.67 & 83.23 & 83.08 & 84.35 & 83.99 & 84.07 & 84.53 & 84.70 & 84.40 & 83.31 & 85.01 & 84.03 & 82.50 \\
            & ECML~\cite{ECML}~(AAAI'24) & 83.35 & 82.82 & 82.70 & 84.09 & 83.90 & 83.93 & 84.24 & 84.61 & 84.13 & 82.91 & 84.71 & 83.76 & 82.16 \\
            & CCML~\cite{CCML}~(ACM MM'24) & 83.67 & 83.42 & 83.48 & 83.96 & 83.53 & 83.71 & 84.63 & 84.70 & 84.33 & 83.61 & 85.02 & 84.01 & 82.21 \\
            & MAMC~\cite{MAMC}~(ICLR'25) & 80.39 & 77.99 & 78.31 & 80.32 & 78.13 & 79.82 & 82.43 & 78.92 & 82.65 & 79.35 & 83.48 & 80.16 & 76.00 \\
            & TMCEK~\cite{TMCEK}~(ICML'25) & 82.19 & 81.46 & 80.75 & 82.44 & 82.16 & 82.31 & 83.44 & 83.60 & 82.86 & 82.03 & 83.82 & 82.46 & 80.47 \\
            & FUML~\cite{FUML}~(ICML'25) & 78.15 & 76.65 & 75.68 & 78.77 & 76.60 & 77.97 & 80.65 & 79.53 & 80.43 & 77.51 & 80.76 & 78.43 & 75.12 \\
            & RML~\cite{RML}~(ICCV'25) & 75.53 & 75.45 & 75.43 & 75.71 & 75.48 & 75.63 & 75.99 & 75.73 & 76.05 & 74.39 & 76.28 & 75.61 & 74.74 \\
            & GTMC-HOA~\cite{GTMC-HOA}~(TMM'26) & 83.30 & 83.06 & 83.24 & 83.66 & 83.61 & 83.45 & 84.30 & 83.94 & 84.41 & 83.31 & 84.75 & 83.73 & 82.27 \\
            & TMLC~\cite{TMLC}~(AAAI'26) & \second{84.88} & \second{84.47} & \second{84.43} & \second{85.24} & \second{85.05} & \second{85.10} & \second{85.43} & \second{85.24} & \second{85.55} & \second{84.19} & \second{85.56} & \second{85.01} & \second{83.67} \\
            & BML~\cite{BML}~(CVPR'26) & 81.21 & 80.37 & 80.95 & 81.17 & 80.77 & 80.92 & 82.17 & 79.48 & 82.42 & 81.32 & 82.61 & 81.22 & 79.16 \\
            & \textbf{MRR (Ours)} & \best{86.21} & \best{85.88} & \best{86.07} & \best{86.19} & \best{85.82} & \best{86.02} & \best{87.03} & \best{86.39} & \best{86.91} & \best{86.14} & \best{87.15} & \best{86.35} & \best{85.11} \\
            \specialrule{0.7pt}{0.8pt}{0.8pt}
            \multirow{11}{*}{F1} & TMC~\cite{TMC}~(ICLR'21) & 82.09 & 81.70 & 81.51 & 83.10 & \second{82.99} & 82.98 & 83.27 & \second{83.26} & 83.31 & 82.09 & 83.74 & 82.73 & 80.83 \\
            & ECML~\cite{ECML}~(AAAI'24) & 81.65 & 81.40 & 81.03 & 82.64 & 82.74 & 82.47 & 82.71 & 82.99 & 82.86 & 81.62 & 83.13 & 82.29 & 80.35 \\
            & CCML~\cite{CCML}~(ACM MM'24) & 82.00 & \second{82.10} & \second{82.17} & 82.82 & 82.93 & 82.46 & 83.24 & 83.25 & 83.29 & \second{82.41} & 83.65 & 82.76 & 80.48 \\
            & MAMC~\cite{MAMC}~(ICLR'25) & 69.47 & 66.71 & 67.41 & 69.70 & 67.39 & 69.18 & 72.24 & 67.89 & 72.27 & 69.06 & 73.33 & 69.51 & 64.06 \\
            & TMCEK~\cite{TMCEK}~(ICML'25) & 79.16 & 79.13 & 78.58 & 80.11 & 80.56 & 79.88 & 80.84 & 80.94 & 80.44 & 79.52 & 81.37 & 80.05 & 77.86 \\
            & FUML~\cite{FUML}~(ICML'25) & 71.92 & 70.12 & 69.30 & 72.86 & 70.28 & 71.88 & 75.48 & 73.86 & 75.00 & 71.38 & 75.28 & 72.49 & 67.77 \\
            & RML~\cite{RML}~(ICCV'25) & 50.92 & 50.85 & 50.86 & 51.10 & 50.92 & 51.03 & 51.28 & 51.11 & 51.30 & 50.18 & 51.44 & 51.00 & 50.44 \\
            & GTMC-HOA~\cite{GTMC-HOA}~(TMM'26) & 79.14 & 78.95 & 79.15 & 79.44 & 79.47 & 79.32 & 80.30 & 79.75 & 80.39 & 79.25 & 80.74 & 79.63 & 77.65 \\
            & TMLC~\cite{TMLC}~(AAAI'26) & \second{82.47} & 81.99 & 81.90 & \second{83.26} & 82.86 & \second{83.19} & \second{83.47} & 83.11 & \second{83.84} & 82.18 & \second{83.77} & \second{82.91} & \second{81.26} \\
            & BML~\cite{BML}~(CVPR'26) & 76.43 & 75.34 & 76.11 & 76.36 & 75.93 & 75.95 & 77.44 & 75.17 & 77.79 & 76.56 & 77.87 & 76.45 & 74.19 \\
            & \textbf{MRR (Ours)} & \best{85.32} & \best{84.93} & \best{85.23} & \best{85.45} & \best{85.08} & \best{85.23} & \best{86.25} & \best{85.49} & \best{86.18} & \best{85.41} & \best{86.12} & \best{85.52} & \best{84.21} \\
            \specialrule{1.0pt}{0pt}{0pt}
        \end{tabular}
    \end{adjustbox}
\end{table}

\subsection{Robustness to Multimodal Quality Degradation}
\label{sec:supp-sun-replacement}

Tables~\ref{tab:compact-sun-de-replace} and~\ref{tab:compact-sun-de-trunc} summarize all twenty-two multimodal
quality degradation conditions on SUN R-D-T, pairing each of the eleven visual operators with \texttt{Word
Replacement} and \texttt{Text Truncation}, respectively. Under \texttt{Word Replacement}
(Table~\ref{tab:compact-sun-de-replace}), MRR attains the highest eleven-rate average Acc and Macro-F1 under
every visual operator, averaging $68.80\%$ Acc and $59.19\%$ Macro-F1 across all eleven conditions versus
$67.19\%$ Acc for TMLC and $58.46\%$ Macro-F1 for BML.

\clearpage
Replacing \texttt{Word Replacement} with \texttt{Text Truncation} (Table~\ref{tab:compact-sun-de-trunc})
produces closely matching trends across every operator: MRR's eleven-operator average changes only marginally
from $68.80\% / 59.19\%$ to $68.75\% / 59.17\%$, maintaining a consistent lead over both TMLC
($67.09\% / 55.95\%$) and BML ($66.74\% / 58.48\%$). This confirms that MRR's multimodal performance is stable
across distinct textual degradation mechanisms.

\begin{table}[!htbp]
    \centering
    \caption{Complete multimodal quality degradation results on SUN R-D-T across all eleven visual operators
        paired with \texttt{Word Replacement} for corrupted text views. Each operator column reports the
        five-seed mean (\%) averaged over eleven noise rates (0\%--100\%); \textbf{Avg.} and \textbf{@100\%}
        report the eleven-operator averages over all rates and at 100\% corruption, respectively.}
    \label{tab:compact-sun-de-replace}
    \begin{adjustbox}{width=\linewidth}
        \renewcommand{\arraystretch}{1.06}
        \setlength{\tabcolsep}{2.75pt}
        \begin{tabular}{@{}c|l|ccc|cccc|cccc|cc@{}}
            \specialrule{1.0pt}{0pt}{1.5pt}
            \multirow{2}{*}{\textbf{Metric}} & \multirow{2}{*}{\textbf{Method}} & \multicolumn{3}{c|}{\textbf{Noise}} & \multicolumn{4}{c|}{\textbf{Blur}} & \multicolumn{4}{c|}{\textbf{Digital}} & \multicolumn{2}{c}{\textbf{Overall}} \\
            \cline{3-15}
            &  & \textbf{Gauss.} & \textbf{Shot} & \textbf{Imp.} & \textbf{Defoc.} & \textbf{Glass} & \textbf{Mot.} & \textbf{Zoom} & \textbf{Contr.} & \textbf{Pixel.} & \textbf{Elast.} & \textbf{JPEG} & \textbf{Avg.} & \textbf{@100\%} \\
            \specialrule{0.5pt}{0.5pt}{0.5pt}
            \multirow{11}{*}{Acc.} & TMC~\cite{TMC}~(ICLR'21) & 66.10 & 66.14 & 66.08 & 65.79 & 65.91 & 65.71 & 65.73 & 66.12 & 66.37 & 66.30 & 66.37 & 66.06 & 64.99 \\
            & ECML~\cite{ECML}~(AAAI'24) & 64.71 & 64.72 & 64.69 & 64.59 & 64.59 & 64.54 & 64.45 & 64.79 & 65.07 & 64.96 & 64.95 & 64.73 & 63.57 \\
            & CCML~\cite{CCML}~(ACM MM'24) & 66.14 & 66.16 & 66.28 & 65.93 & 65.91 & 66.05 & 65.39 & 66.27 & 66.54 & 66.51 & 66.50 & 66.15 & 64.90 \\
            & MAMC~\cite{MAMC}~(ICLR'25) & 61.35 & 61.39 & 61.39 & 61.55 & 61.56 & 61.46 & 61.93 & 61.48 & 62.49 & 61.93 & 62.26 & 61.71 & 58.97 \\
            & TMCEK~\cite{TMCEK}~(ICML'25) & 64.27 & 64.28 & 64.27 & 64.10 & 64.13 & 64.10 & 63.99 & 64.37 & 64.57 & 64.48 & 64.54 & 64.28 & 63.18 \\
            & FUML~\cite{FUML}~(ICML'25) & 66.51 & 66.55 & 66.48 & 66.54 & 66.70 & 66.55 & 66.80 & 66.63 & 67.26 & 67.19 & 67.21 & 66.77 & 65.09 \\
            & RML~\cite{RML}~(ICCV'25) & 63.24 & 63.23 & 63.24 & 63.28 & 63.37 & 63.24 & 63.67 & 63.19 & 64.12 & 63.85 & 63.96 & 63.49 & 61.78 \\
            & GTMC-HOA~\cite{GTMC-HOA}~(TMM'26) & 65.89 & 65.90 & 65.90 & 65.79 & 65.80 & 65.80 & 65.73 & 65.96 & 66.30 & 66.22 & 66.28 & 65.96 & 64.41 \\
            & TMLC~\cite{TMLC}~(AAAI'26) & \second{67.23} & \second{67.21} & \second{67.19} & \second{66.94} & \second{66.96} & \second{66.85} & 66.79 & \second{67.34} & \second{67.55} & \second{67.54} & \second{67.48} & \second{67.19} & \second{66.04} \\
            & BML~\cite{BML}~(CVPR'26) & 66.35 & 66.33 & 66.39 & 66.72 & 66.80 & 66.72 & \second{66.94} & 67.02 & 67.05 & 66.97 & 66.98 & 66.75 & 65.23 \\
            & \textbf{MRR (Ours)} & \best{68.39} & \best{68.38} & \best{68.46} & \best{68.68} & \best{68.75} & \best{68.61} & \best{68.92} & \best{68.64} & \best{69.36} & \best{69.39} & \best{69.25} & \best{68.80} & \best{67.22} \\
            \specialrule{0.7pt}{0.8pt}{0.8pt}
            \multirow{11}{*}{F1} & TMC~\cite{TMC}~(ICLR'21) & 54.89 & 54.95 & 54.88 & 54.49 & 54.65 & 54.39 & 54.51 & 54.93 & 55.21 & 55.14 & 55.19 & 54.84 & 53.67 \\
            & ECML~\cite{ECML}~(AAAI'24) & 52.47 & 52.49 & 52.43 & 52.27 & 52.28 & 52.20 & 52.07 & 52.61 & 52.74 & 52.68 & 52.65 & 52.44 & 51.37 \\
            & CCML~\cite{CCML}~(ACM MM'24) & 54.36 & 54.37 & 54.48 & 54.05 & 54.06 & 54.14 & 53.49 & 54.52 & 54.70 & 54.68 & 54.64 & 54.32 & 53.02 \\
            & MAMC~\cite{MAMC}~(ICLR'25) & 54.93 & 55.00 & 54.98 & 54.98 & 54.95 & 54.92 & 55.23 & 55.03 & 55.73 & 55.45 & 55.47 & 55.15 & 52.78 \\
            & TMCEK~\cite{TMCEK}~(ICML'25) & 51.70 & 51.75 & 51.67 & 51.43 & 51.45 & 51.44 & 51.28 & 51.84 & 51.88 & 51.77 & 51.87 & 51.64 & 50.49 \\
            & FUML~\cite{FUML}~(ICML'25) & 55.99 & 55.99 & 55.94 & 55.82 & 56.01 & 55.82 & 56.18 & 56.09 & 56.75 & 56.60 & 56.68 & 56.17 & 54.26 \\
            & RML~\cite{RML}~(ICCV'25) & 53.10 & 53.14 & 53.11 & 53.12 & 53.16 & 53.09 & 53.29 & 53.15 & 53.78 & 53.59 & 53.64 & 53.29 & 51.89 \\
            & GTMC-HOA~\cite{GTMC-HOA}~(TMM'26) & 54.26 & 54.26 & 54.22 & 54.06 & 54.10 & 54.07 & 54.03 & 54.33 & 54.69 & 54.62 & 54.62 & 54.30 & 52.77 \\
            & TMLC~\cite{TMLC}~(AAAI'26) & 56.12 & 56.11 & 56.08 & 55.77 & 55.80 & 55.66 & 55.67 & 56.27 & 56.44 & 56.42 & 56.35 & 56.06 & 54.87 \\
            & BML~\cite{BML}~(CVPR'26) & \second{58.11} & \second{58.09} & \second{58.13} & \second{58.36} & \second{58.43} & \second{58.34} & \second{58.59} & \second{58.73} & \second{58.85} & \second{58.79} & \second{58.68} & \second{58.46} & \second{56.89} \\
            & \textbf{MRR (Ours)} & \best{58.93} & \best{58.89} & \best{59.01} & \best{58.94} & \best{59.03} & \best{58.89} & \best{59.25} & \best{59.05} & \best{59.71} & \best{59.82} & \best{59.54} & \best{59.19} & \best{57.64} \\
            \specialrule{1.0pt}{0pt}{0pt}
        \end{tabular}
    \end{adjustbox}
\end{table}

\begin{table}[!htbp]
    \centering
    \caption{Complete multimodal quality degradation results on SUN R-D-T across all eleven visual operators
        paired with \texttt{Text Truncation} for corrupted text views. Each operator column reports the
        five-seed mean (\%) averaged over eleven noise rates (0\%--100\%); \textbf{Avg.} and \textbf{@100\%}
        report the eleven-operator averages over all rates and at 100\% corruption, respectively.}
    \label{tab:compact-sun-de-trunc}
    \begin{adjustbox}{width=\linewidth}
        \renewcommand{\arraystretch}{1.06}
        \setlength{\tabcolsep}{2.75pt}
        \begin{tabular}{@{}c|l|ccc|cccc|cccc|cc@{}}
            \specialrule{1.0pt}{0pt}{1.5pt}
            \multirow{2}{*}{\textbf{Metric}} & \multirow{2}{*}{\textbf{Method}} & \multicolumn{3}{c|}{\textbf{Noise}} & \multicolumn{4}{c|}{\textbf{Blur}} & \multicolumn{4}{c|}{\textbf{Digital}} & \multicolumn{2}{c}{\textbf{Overall}} \\
            \cline{3-15}
            &  & \textbf{Gauss.} & \textbf{Shot} & \textbf{Imp.} & \textbf{Defoc.} & \textbf{Glass} & \textbf{Mot.} & \textbf{Zoom} & \textbf{Contr.} & \textbf{Pixel.} & \textbf{Elast.} & \textbf{JPEG} & \textbf{Avg.} & \textbf{@100\%} \\
            \specialrule{0.5pt}{0.5pt}{0.5pt}
            \multirow{11}{*}{Acc.} & TMC~\cite{TMC}~(ICLR'21) & 65.98 & 66.02 & 65.96 & 65.67 & 65.78 & 65.58 & 65.60 & 66.00 & 66.24 & 66.17 & 66.24 & 65.93 & 64.80 \\
            & ECML~\cite{ECML}~(AAAI'24) & 64.52 & 64.52 & 64.49 & 64.39 & 64.39 & 64.34 & 64.26 & 64.60 & 64.87 & 64.76 & 64.75 & 64.54 & 63.24 \\
            & CCML~\cite{CCML}~(ACM MM'24) & 65.97 & 65.99 & 66.11 & 65.76 & 65.74 & 65.87 & 65.22 & 66.10 & 66.37 & 66.34 & 66.33 & 65.98 & 64.54 \\
            & MAMC~\cite{MAMC}~(ICLR'25) & 61.50 & 61.54 & 61.54 & 61.69 & 61.71 & 61.61 & 62.08 & 61.63 & 62.63 & 62.08 & 62.41 & 61.86 & 59.22 \\
            & TMCEK~\cite{TMCEK}~(ICML'25) & 63.96 & 63.98 & 63.96 & 63.80 & 63.83 & 63.79 & 63.68 & 64.07 & 64.27 & 64.17 & 64.24 & 63.98 & 62.45 \\
            & FUML~\cite{FUML}~(ICML'25) & 66.47 & 66.51 & 66.44 & 66.51 & 66.66 & 66.52 & 66.76 & 66.59 & 67.22 & 67.15 & 67.17 & 66.73 & 65.07 \\
            & RML~\cite{RML}~(ICCV'25) & 63.27 & 63.26 & 63.27 & 63.31 & 63.40 & 63.26 & 63.70 & 63.21 & 64.14 & 63.88 & 63.99 & 63.52 & 61.87 \\
            & GTMC-HOA~\cite{GTMC-HOA}~(TMM'26) & 65.59 & 65.60 & 65.59 & 65.49 & 65.49 & 65.50 & 65.43 & 65.65 & 66.00 & 65.91 & 65.97 & 65.66 & 64.00 \\
            & TMLC~\cite{TMLC}~(AAAI'26) & \second{67.13} & \second{67.12} & \second{67.09} & \second{66.85} & \second{66.87} & \second{66.76} & 66.69 & \second{67.24} & \second{67.45} & \second{67.44} & \second{67.39} & \second{67.09} & \second{65.87} \\
            & BML~\cite{BML}~(CVPR'26) & 66.34 & 66.31 & 66.37 & 66.71 & 66.78 & 66.70 & \second{66.92} & 67.01 & 67.04 & 66.95 & 66.97 & 66.74 & 65.18 \\
            & \textbf{MRR (Ours)} & \best{68.33} & \best{68.34} & \best{68.40} & \best{68.64} & \best{68.69} & \best{68.55} & \best{68.85} & \best{68.59} & \best{69.30} & \best{69.34} & \best{69.20} & \best{68.75} & \best{67.11} \\
            \specialrule{0.7pt}{0.8pt}{0.8pt}
            \multirow{11}{*}{F1} & TMC~\cite{TMC}~(ICLR'21) & 54.76 & 54.81 & 54.76 & 54.37 & 54.52 & 54.26 & 54.38 & 54.80 & 55.08 & 55.01 & 55.06 & 54.71 & 53.47 \\
            & ECML~\cite{ECML}~(AAAI'24) & 52.36 & 52.38 & 52.33 & 52.16 & 52.17 & 52.09 & 51.95 & 52.49 & 52.63 & 52.57 & 52.54 & 52.33 & 51.24 \\
            & CCML~\cite{CCML}~(ACM MM'24) & 54.15 & 54.15 & 54.27 & 53.84 & 53.85 & 53.93 & 53.27 & 54.31 & 54.49 & 54.46 & 54.43 & 54.10 & 52.60 \\
            & MAMC~\cite{MAMC}~(ICLR'25) & 55.14 & 55.21 & 55.19 & 55.19 & 55.16 & 55.13 & 55.44 & 55.24 & 55.94 & 55.66 & 55.68 & 55.36 & 53.15 \\
            & TMCEK~\cite{TMCEK}~(ICML'25) & 51.40 & 51.45 & 51.39 & 51.14 & 51.15 & 51.15 & 50.98 & 51.55 & 51.58 & 51.47 & 51.57 & 51.35 & 49.84 \\
            & FUML~\cite{FUML}~(ICML'25) & 55.95 & 55.96 & 55.91 & 55.78 & 55.98 & 55.79 & 56.14 & 56.05 & 56.71 & 56.56 & 56.64 & 56.13 & 54.25 \\
            & RML~\cite{RML}~(ICCV'25) & 53.12 & 53.16 & 53.13 & 53.13 & 53.18 & 53.10 & 53.31 & 53.16 & 53.79 & 53.60 & 53.65 & 53.30 & 51.99 \\
            & GTMC-HOA~\cite{GTMC-HOA}~(TMM'26) & 53.90 & 53.90 & 53.87 & 53.70 & 53.73 & 53.71 & 53.67 & 53.97 & 54.32 & 54.26 & 54.26 & 53.94 & 52.35 \\
            & TMLC~\cite{TMLC}~(AAAI'26) & 56.01 & 56.00 & 55.97 & 55.67 & 55.69 & 55.56 & 55.56 & 56.16 & 56.33 & 56.31 & 56.24 & 55.95 & 54.59 \\
            & BML~\cite{BML}~(CVPR'26) & \second{58.12} & \second{58.10} & \second{58.14} & \second{58.38} & \second{58.44} & \second{58.35} & \second{58.61} & \second{58.75} & \second{58.87} & \second{58.80} & \second{58.69} & \second{58.48} & \second{56.83} \\
            & \textbf{MRR (Ours)} & \best{58.91} & \best{58.89} & \best{58.99} & \best{58.94} & \best{59.02} & \best{58.87} & \best{59.23} & \best{59.04} & \best{59.68} & \best{59.80} & \best{59.52} & \best{59.17} & \best{57.51} \\
            \specialrule{1.0pt}{0pt}{0pt}
        \end{tabular}
    \end{adjustbox}
\end{table}

\clearpage
\subsection{Extended Ablation Studies}
\label{sec:supp-ablations}

Table~\ref{tab:compact-ablation-master} unifies the loss ablation across noisy correspondence, hybrid view
noise, and the eleven-operator quality-degradation averages on FG3D and both textual protocols on SUN R-D-T.
Every configuration retains the classification loss. Combining distribution and count supervision (\#4)
consistently outperforms either loss alone (\#1 or \#2) under noisy correspondence and hybrid noise, and
adding fusion calibration (\#7) yields further consistent gains across every benchmark and all thirty-three
degradation conditions (raising SUN R-D-T eleven-operator average accuracy by $+1.37$ points under
\texttt{Word Replacement} and $+1.33$ points under \texttt{Text Truncation}, and improving hybrid-noise
accuracy on both FG3D and SUN R-D-T).

\begin{table}[!htbp]
    \centering
    \caption{Unified loss ablation across noisy correspondence, hybrid test-time view noise, and quality
        degradation (averaged over all eleven noise rates from 0\% to 100\%). Every configuration retains the
        classification loss. Panel~(a) reports mean $\pm$ std across seeds for noisy correspondence and hybrid
        noise; Panel~(b) reports the five-seed mean averaged across all eleven visual degradation operators on
        FG3D and both textual protocols on SUN R-D-T.}
    \label{tab:compact-ablation-master}
    \begin{adjustbox}{width=\linewidth}
        \renewcommand{\arraystretch}{1.06}
        \setlength{\tabcolsep}{2.5pt}
        \begin{tabular}{@{}c|ccc|w{c}{40pt}|*{3}{*{2}{w{c}{40pt}}|}*{2}{w{c}{40pt}}@{}}
            \specialrule{1.0pt}{0pt}{1.5pt}
            \multicolumn{13}{c}{\textbf{(a) Noisy Correspondence and Hybrid Test-Time View Noise (Mean $\pm$ Std)}} \\
            \specialrule{0.5pt}{0.5pt}{0.5pt}
            \multirow{2}{*}{\textbf{No.}} & \multicolumn{3}{c|}{\textbf{Losses}} & \textbf{Feat. NC} & \multicolumn{2}{c|}{\textbf{FG3D NC}} & \multicolumn{2}{c|}{\textbf{SUN NC}} & \multicolumn{2}{c|}{\textbf{FG3D Hybrid}} & \multicolumn{2}{c}{\textbf{SUN Hybrid}} \\
            \cline{2-13}
            & $\mathcal{L}_{\mathrm{dist}}$ & $\mathcal{L}_{\mathrm{count}}$ & $\mathcal{L}_{\alpha}$ & \textbf{Acc.} & \textbf{Acc.} & \textbf{F1} & \textbf{Acc.} & \textbf{F1} & \textbf{Acc.} & \textbf{F1} & \textbf{Acc.} & \textbf{F1} \\
            \specialrule{0.5pt}{0.5pt}{0.5pt}
            \#1 & \checkmark &  &  & 73.26$\pm$0.25 & 81.15$\pm$0.27 & 80.20$\pm$0.43 & 65.94$\pm$0.49 & 55.67$\pm$0.60 & 83.12$\pm$0.26 & 82.17$\pm$0.41 & 65.87$\pm$0.48 & 55.62$\pm$0.55 \\
            \#2 &  & \checkmark &  & 69.77$\pm$0.30 & 79.19$\pm$0.27 & 76.97$\pm$0.40 & 65.04$\pm$0.52 & 54.81$\pm$0.70 & 82.82$\pm$0.23 & 81.12$\pm$0.32 & 66.25$\pm$0.38 & 55.95$\pm$0.49 \\
            \#3 &  &  & \checkmark & 69.64$\pm$0.18 & 79.99$\pm$0.23 & 77.84$\pm$0.36 & 64.25$\pm$0.24 & 53.95$\pm$0.43 & 83.27$\pm$0.23 & 81.65$\pm$0.17 & 65.38$\pm$0.24 & 55.08$\pm$0.43 \\
            \#4 & \checkmark & \checkmark &  & \second{76.76$\pm$0.17} & \second{84.66$\pm$0.18} & \second{84.38$\pm$0.35} & \second{67.50$\pm$0.50} & \second{57.71$\pm$0.48} & \second{85.61$\pm$0.16} & \best{85.12$\pm$0.21} & \second{67.39$\pm$0.54} & \second{57.65$\pm$0.55} \\
            \#5 & \checkmark &  & \checkmark & 73.36$\pm$0.24 & 81.99$\pm$0.28 & 80.92$\pm$0.27 & 65.99$\pm$0.28 & 55.81$\pm$0.14 & 83.67$\pm$0.21 & 82.51$\pm$0.12 & 66.16$\pm$0.25 & 55.96$\pm$0.25 \\
            \#6 &  & \checkmark & \checkmark & 69.78$\pm$0.21 & 79.81$\pm$0.26 & 77.62$\pm$0.35 & 64.85$\pm$0.30 & 54.72$\pm$0.17 & 83.18$\pm$0.21 & 81.53$\pm$0.18 & 66.06$\pm$0.27 & 55.94$\pm$0.29 \\
            \specialrule{0.4pt}{0.5pt}{0.5pt}
            \#7 & \checkmark & \checkmark & \checkmark & \best{77.02$\pm$0.19} & \best{84.99$\pm$0.08} & \best{84.44$\pm$0.13} & \best{68.24$\pm$0.48} & \best{58.68$\pm$0.53} & \best{85.82$\pm$0.12} & \second{85.04$\pm$0.11} & \best{68.26$\pm$0.52} & \best{58.73$\pm$0.63} \\
            \specialrule{1.0pt}{0pt}{0pt}
        \end{tabular}
    \end{adjustbox}
    \par\vspace{8pt}
    \begin{adjustbox}{max width=\linewidth}
        \renewcommand{\arraystretch}{1.06}
        \setlength{\tabcolsep}{6pt}
        \begin{tabular}{@{}c|ccc|cc|cc|cc@{}}
            \specialrule{1.0pt}{0pt}{1.5pt}
            \multicolumn{10}{c}{\textbf{(b) Quality Degradation Summary (Averaged across All 11 Visual Operators)}} \\
            \specialrule{0.5pt}{0.5pt}{0.5pt}
            \multirow{2}{*}{\textbf{No.}} & \multicolumn{3}{c|}{\textbf{Losses}} & \multicolumn{2}{c|}{\textbf{FG3D (11 ops)}} & \multicolumn{2}{c|}{\textbf{SUN + Word Repl.}} & \multicolumn{2}{c}{\textbf{SUN + Text Trunc.}} \\
            \cline{2-10}
            & $\mathcal{L}_{\mathrm{dist}}$ & $\mathcal{L}_{\mathrm{count}}$ & $\mathcal{L}_{\alpha}$ & \textbf{Acc.} & \textbf{F1} & \textbf{Acc.} & \textbf{F1} & \textbf{Acc.} & \textbf{F1} \\
            \specialrule{0.5pt}{0.5pt}{0.5pt}
            \#1 & \checkmark &  &  & 83.99 & 82.91 & 66.07 & 55.89 & 66.07 & 55.93 \\
            \#2 &  & \checkmark &  & 84.93 & 83.41 & \second{67.73} & 57.46 & \second{67.70} & 57.45 \\
            \#3 &  &  & \checkmark & 85.23 & 83.75 & 66.69 & 56.41 & 66.67 & 56.38 \\
            \#4 & \checkmark & \checkmark &  & \second{85.67} & \second{85.16} & 67.43 & \second{57.75} & 67.42 & \second{57.76} \\
            \#5 & \checkmark &  & \checkmark & 84.80 & 83.66 & 66.87 & 56.69 & 66.86 & 56.72 \\
            \#6 &  & \checkmark & \checkmark & 85.19 & 83.65 & 67.44 & 57.39 & 67.45 & 57.38 \\
            \specialrule{0.4pt}{0.5pt}{0.5pt}
            \#7 & \checkmark & \checkmark & \checkmark & \best{86.35} & \best{85.52} & \best{68.80} & \best{59.19} & \best{68.75} & \best{59.17} \\
            \specialrule{1.0pt}{0pt}{0pt}
        \end{tabular}
    \end{adjustbox}
\end{table}

\clearpage
\subsection{Parameter Analysis}
\label{sec:supp-parameter-analysis}

\begin{figure}[!htbp]
    \centering
    \begin{minipage}[b]{0.49\linewidth}
        \centering
        \includegraphics[width=\linewidth]{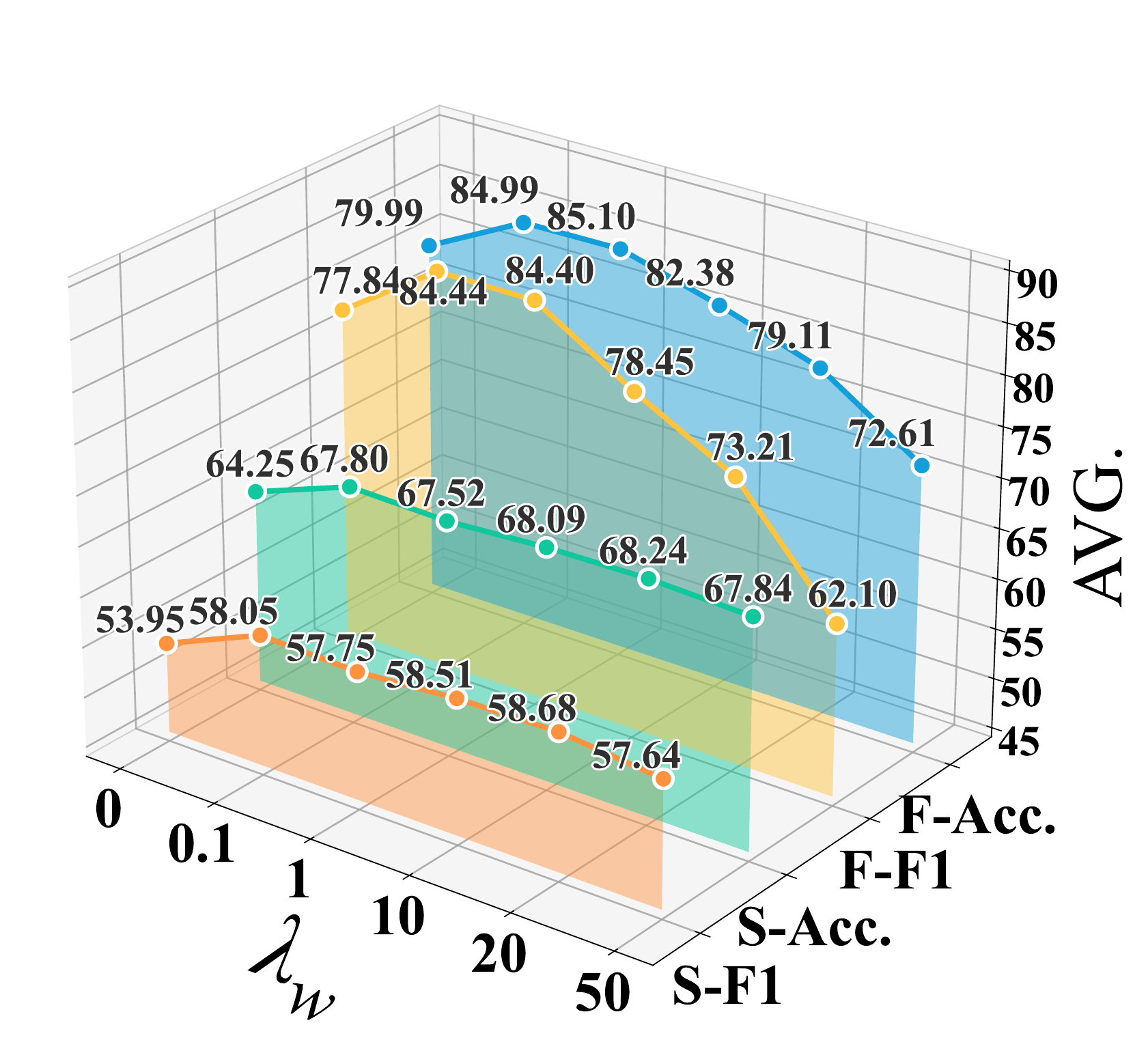}
        \panelcaption{(a) Noisy Correspondence}
    \end{minipage}\hfill
    \begin{minipage}[b]{0.49\linewidth}
        \centering
        \includegraphics[width=\linewidth]{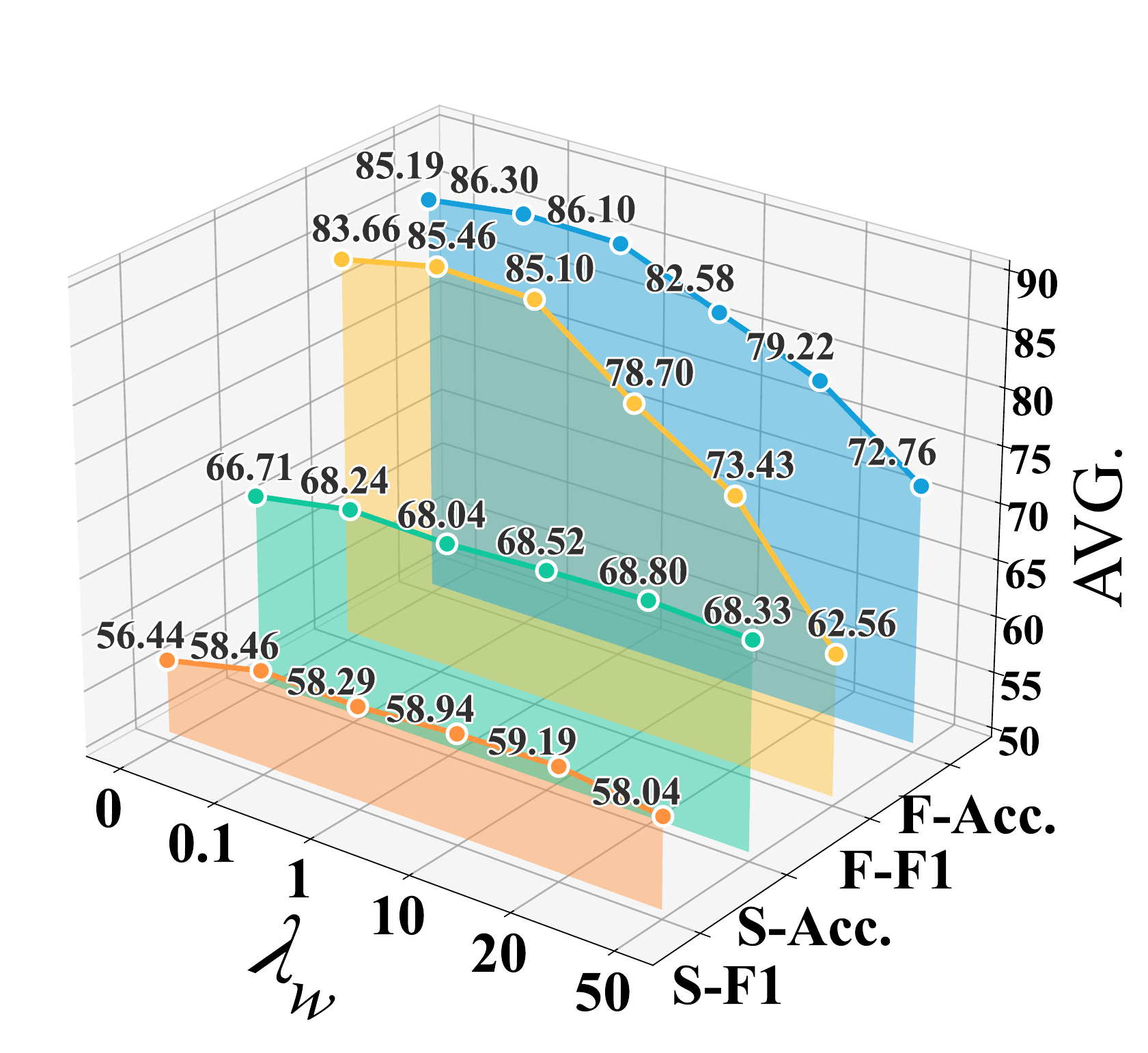}
        \panelcaption{(b) Quality Degradation}
    \end{minipage}
    \caption{Effect of the reliability-supervision weight $\lambda_w$ on FG3D and SUN R-D-T under (a)
        test-time view noisy correspondence and (b) test-time view quality degradation. F and S denote FG3D
        and SUN R-D-T, respectively. Accuracy and Macro-F1 are averaged over eleven noise rates from 0\% to
        100\%; panel (b) additionally averages over the six degradation settings.}
    \label{para-analysis}
\end{figure}

We study the sensitivity to $\lambda_w$, which balances the distribution and count losses against the
classification objective, by varying it over $\{0,0.1,1,10,20,50\}$ on FG3D and SUN R-D-T under noisy
correspondence and quality degradation. As shown in~\Cref{para-analysis}, introducing reliability supervision
substantially improves correspondence-noise robustness, \ie, increasing $\lambda_w$ from $0$ to $0.1$ raises
FG3D accuracy from $79.99\%$ to $84.99\%$ and SUN R-D-T accuracy from $64.25\%$ to $67.80\%$. The preferred
weight nevertheless differs between datasets. FG3D performs best at $0.1$ or $1$, depending on the metric and
noise setting, before declining at larger weights; SUN R-D-T varies more modestly across nonzero weights and
reaches its highest accuracy and Macro-F1 at $20$ in both settings. These trends suggest that reliability
supervision needs to be balanced with learning discriminative representations, \ie, too little provides
insufficient guidance for view weighting, while too much can compromise classification, particularly on FG3D.

\end{document}